\documentclass[10pt,twocolumn,letterpaper]{article}

\PassOptionsToPackage{table}{xcolor}
\usepackage[pagenumbers]{cvpr}

\usepackage{url}
\usepackage{booktabs}
\usepackage{multirow}
\usepackage{adjustbox}
\usepackage[most]{tcolorbox}
\usepackage{capt-of}
\usepackage{enumitem}
\usepackage{caption}
\usepackage{alltt}

\definecolor{findingbg}{HTML}{F1F2FA}

\newtcolorbox{findingbox}{
    colback=findingbg,
    colframe=findingbg,
    boxrule=0pt,
    arc=2mm,
    left=2.5mm,
    right=2.5mm,
    top=1.5mm,
    bottom=1.5mm,
    before skip=6pt,
    after skip=6pt,
}

\usepackage{array}

\definecolor{DBOverallBg}{HTML}{F0F6FC}
\definecolor{DBBestBg}{HTML}{DCEBFA}
\definecolor{DBBlue}{HTML}{244E7A}
\definecolor{DBGroupBg}{HTML}{F1F3F5}
\definecolor{DBGain}{HTML}{267A63}

\newcommand{\dbbest}[1]{%
  \cellcolor{DBBestBg}\textcolor{DBBlue}{\textbf{#1}}%
}

\newcommand{\dbopen}[1]{%
  \textcolor{DBBlue}{\textbf{\underline{#1}}}%
}

\newcommand{\dbgain}[1]{%
  \textcolor{DBGain}{\textbf{#1}}%
}

\definecolor{promptheader}{HTML}{CDD7E3}
\definecolor{promptbg}{HTML}{F6F8FB}
\definecolor{promptblue}{HTML}{4D709E}
\definecolor{promptborder}{HTML}{CDD7E3}

\tcbuselibrary{skins,breakable}

\definecolor{promptbackground}{HTML}{F6F7F9}
\definecolor{promptborder}{HTML}{CBD5E1}
\definecolor{prompttitle}{HTML}{334155}
\definecolor{promptaccent}{HTML}{4F73A8}

\tcbset{
  cvprprompt/.style={
    enhanced,
    breakable,
    width=\textwidth,
    colback=promptbackground,
    colframe=promptborder,
    colbacktitle=promptborder,
    coltitle=prompttitle,
    fonttitle=\normalfont\bfseries\normalsize,
    fontupper=\normalfont\normalsize,
    boxrule=0.4pt,
    leftrule=2pt,
    arc=2pt,
    left=10pt, right=10pt,
    top=8pt, bottom=8pt,
    toptitle=3pt, bottomtitle=3pt,
    before skip=8pt, after skip=8pt
  }
}

\providecommand{\promptsection}[1]{}
\renewcommand{\promptsection}[1]{%
  \par\addvspace{7pt}%
  \noindent{\color{promptaccent}\bfseries #1}\par\nobreak
}

\definecolor{cvprblue}{rgb}{0.21,0.49,0.74}
\usepackage[pagebackref,breaklinks,colorlinks,allcolors=cvprblue]{hyperref}

\newcommand{\dbappendixref}[1]{\hyperref[#1]{Appendix~\ref*{#1}}}

\def\confName{CVPR}
\def\confYear{2027}

\title{DiffBench: How Well Do MLLMs Understand Visual Differences?}

\author{
Yu Cheng$^{1,\dagger}$ \quad
Wenshan Wu$^{2}$ \quad
Jin Jiang$^{3}$ \quad
Haolin Yang$^{3}$ \\[2pt]
Yupan Huang$^{2}$ \quad
Yan Xia$^{2}$ \quad
Lei Cui$^{2}$ \quad
Furu Wei$^{2}$ \\[2pt]
$^{1}$University of Edinburgh \quad
$^{2}$Microsoft Research \quad
$^{3}$Peking University\\[2pt]
{\small \url{https://chengjade.github.io/DiffBench/}}
}

\begin{document}
\maketitle

\begingroup
\renewcommand{\thefootnote}{\fnsymbol{footnote}}
\footnotetext[2]{Work done during an internship at Microsoft Research.}
\endgroup

\begin{abstract}
Visual difference detection requires MLLMs to identify and describe discrepancies between images. It plays an important role in vision-to-code, where models compare reconstructed artifacts with visual references to guide refinement. This motivates systematic evaluation of MLLMs' ability to detect visual differences. However, existing benchmarks largely focus on synthetic artifacts or object-centric natural images, offering limited coverage of complex and challenging differences in real world. To address this gap, we introduce DiffBench, a high-quality benchmark featuring diverse and non-synthetic visual differences across real-world documents, including slides, magazines, and reports. We further develop an automated evaluation framework assessing predictions across four dimensions: Layout (page structure), Relation (element positioning and alignment), Content Integrity (content preservation), and Visual Properties (colors, typography, and shapes). Consistent improvements across successive GPT and Kimi generations demonstrate DiffBench's ability to track model progress. Our analysis reveals that while models readily identify obvious differences in missing elements, they struggle with less noticeable discrepancies such as visual properties, layout and etc. Further element-level localization guidance helps improve their detection. Notably, fine-grained differences remain particularly challenging compared to large-scale changes. These findings establish DiffBench as a testbed for advancing visual difference detection.

\end{abstract}

\section{Introduction}
Visual difference detection is a fundamental visual comparison task that requires multimodal large language models (MLLMs) to identify and describe discrepancies between visual inputs~\cite{DBLP:conf/iccv/LiuHHDMH25}. It plays a critical role in vision-to-code, where models reconstruct visual references as editable artifacts and iteratively compare rendered outputs with the originals to guide revisions~\cite{DBLP:conf/acl/LiZLLDZLZ26, DBLP:conf/acl/LinXZLSGDSGLNWZ26, DBLP:journals/corr/abs-2605-30611} (It is also demonstrated in \dbappendixref{sec:appendix_impact_v2c}). The effectiveness of such feedback depends on how accurately MLLMs can identify the underlying visual differences, motivating a systematic evaluation of this capability.

\begin{figure*}[t]
    \centering

    \includegraphics[width=0.98\textwidth]{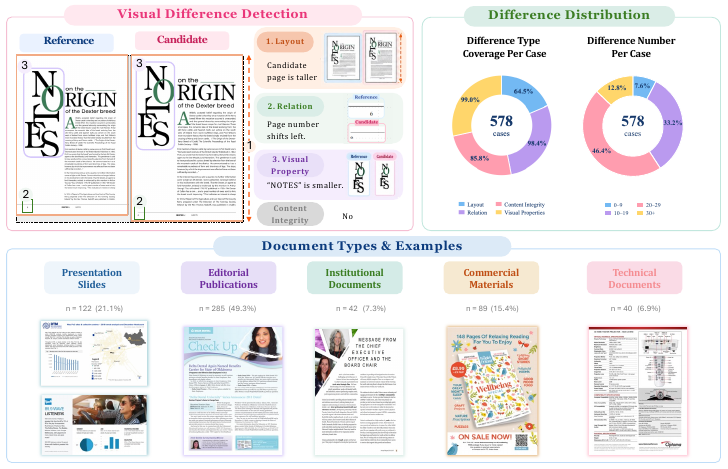}
    \caption{\textbf{Overview of DiffBench.} \textbf{Top left:} The visualization of the visual difference detection and the evaluation across four difference types on this task.
\textbf{Top right:} Difference distribution.
\textbf{Bottom:} Diverse real-world document types and examples in DiffBench.
    }
    \vspace{-5pt}
    \label{fig:teaser}

\end{figure*}

However, existing benchmarks primarily focus on natural images~\cite{DBLP:conf/iccv/LiuHHDMH25, DBLP:journals/corr/abs-2605-04503,DBLP:journals/corr/abs-2609-06245} or controlled modifications to synthetic HTML/CSS pages~\cite{DBLP:journals/corr/abs-2605-29615}, leaving complex, co-occurring visual differences insufficiently explored. Complex real-world documents provide a challenging testbed for studying such differences, as they combine diverse visual elements within hierarchical layouts. Discrepancies can span multiple levels of visual structure, from global layout changes to fine-grained variations in alignment and typography, as shown in \cref{fig:teaser}.

To address the gap, we introduce DiffBench, a high-quality benchmark featuring non-synthetic visual differences in diverse real-world documents. DiffBench comprises 578 reference–candidate image pairs spanning presentation slides, editorial publications, commercial materials, institutional documents, and technical documents, with 12,267 verified visual differences. Rather than introducing artificial perturbations, we generate candidate images through vision-to-code reconstruction, capturing diverse, naturally co-occurring discrepancies. To obtain comprehensive and reliable difference annotations, we develop an agentic MLLM pipeline in which multiple frontier models independently compare document pairs at different levels of granularity, from global layouts to individual visual elements in the agentic mode. Their findings are then cross-verified and consolidated to reduce missed differences, redundant descriptions, and model-specific errors. We further conduct human verification on a subset of image pairs to assess the accuracy and completeness of golden differences.

Another challenge lies in systematically assessing model predictions, as discrepancies in complex documents often involve multiple visual aspects. Given the inherently hierarchical structure of documents, visual differences may arise from global layout and cross-element relations to local content and appearance. We therefore define four complementary evaluation dimensions, \textit{Layout}, \textit{Relation}, \textit{Content Integrity}, and \textit{Visual Properties}, together with corresponding sub-dimensions, enabling comprehensive analysis of both model capability. Each golden difference is annotated with all applicable dimensions, with a subset of these annotations further verified by humans. Building on this taxonomy, we introduce a text-only semantic parsing evaluation that determines whether model predictions correctly capture the relevant aspects of each golden difference within individual dimensions. This enables consistent and reliable dimension-wise evaluation across models without accessing the original images or requiring additional visual reasoning.

Our contributions can be summarized as follows:
\begin{itemize}
    \item We introduce DiffBench, a high-quality benchmark comprising 12,267 verified, non-synthetic visual differences across 578 image pairs from diverse real-world documents.
    \item  We develop a structured evaluation protocol and automated framework for assessing free-form visual difference predictions across four dimensions and their corresponding sub-dimensions.
    \item  We evaluate frontier and open-weight MLLMs, revealing consistent progress across model generations, persistent difficulties in detecting fine-grained differences, and improvements from element-level localization guidance.
\end{itemize}

\section{Related Work}
\paragraph{Vision-to-Code Task.} Recent vision-to-code research increasingly uses MLLMs to reconstruct visual interfaces into executable code~\citep{DBLP:conf/acl/Liang0Q025, DBLP:conf/emnlp/AwalMFLWPAVRRTGR25, DBLP:conf/naacl/SiZLYLY25, DBLP:journals/corr/abs-2507-20766, DBLP:journals/corr/abs-2602-05998, DBLP:conf/acl/LiZLLDZLZ26, DBLP:journals/corr/abs-2609-18844}. Early work mainly adopts a single-pass paradigm that directly translates screenshots or UI designs into HTML/CSS or other executable representations. WAFFLE~\citep{DBLP:conf/acl/Liang0Q025}, for example, trains MLLMs to better model HTML structure and fine-grained discrepancies between reference UIs and rendered outputs, improving reconstruction fidelity. Design2Code~\citep{DBLP:conf/naacl/SiZLYLY25} manually curates 484 webpages to evaluate frontier MLLMs for visual-to-code reconstruction, revealing persistent challenges in visual element recall and layout fidelity. More recent work shifts toward iterative and agentic visual coding~\citep{DBLP:conf/acl/LiZLLDZLZ26, DBLP:journals/corr/abs-2507-20766, DBLP:journals/corr/abs-2602-05998}, where agents repeatedly inspect rendered outputs and refine code using visual feedback. ReLook~\citep{DBLP:conf/acl/LiZLLDZLZ26}, for instance, trains a coding agent with iterative visual refinement guided by an MLLM critic, while related methods use rendering-based feedback or explicit discrepancy signals for self-correction~\citep{DBLP:journals/corr/abs-2507-20766, DBLP:journals/corr/abs-2602-05998}. As this paradigm becomes increasingly important, accurately identifying fine-grained discrepancies between references and rendered outputs serves not only as an evaluation signal, but also as feedback or supervision for improving generation.

\paragraph{Visual Difference Benchmarks.}
Visual difference benchmarks~\citep{DBLP:conf/emnlp/JhamtaniB18, DBLP:conf/emnlp/ForbesKSB19, DBLP:conf/iccv/LiuHHDMH25, DBLP:journals/corr/abs-2605-04503, DBLP:journals/corr/abs-2605-29615} span a variety of settings, most commonly natural images and synthetically constructed visual artifacts. For natural images, prior work mainly studies object- and scene-level differences involving appearance, attributes, presence, and spatial changes~\citep{DBLP:conf/emnlp/JhamtaniB18, DBLP:conf/emnlp/ForbesKSB19, DBLP:conf/iccv/LiuHHDMH25, DBLP:journals/corr/abs-2605-04503, DBLP:journals/corr/abs-2607-01728}. Another line of work considers code-rendered artifacts, where visual differences are introduced through controlled perturbations~\citep{DBLP:journals/corr/abs-2605-29615}. For example, DiffSpot~\citep{DBLP:journals/corr/abs-2605-29615} constructs Web UI pairs by mutating a single CSS property of a target element, while WUICC-bench~\citep{DBLP:journals/corr/abs-2607-01728} applies controlled edits to content, layout, resizing, reordering, and styling. In contrast, DiffBench focuses on complex real-world documents and naturally occurring reconstruction errors, where multiple fine-grained discrepancies may co-occur across layout, spatial relations, content, and visual appearance.

\section{DiffBench: Design and Construction}
\label{sec:diffbench}
To construct DiffBench, we collect diverse real-world documents as reference images and generate candidate images through code-based reconstruction, capturing naturally co-occurring visual discrepancies rather than manually perturbed modifications. We then develop an agentic multi-stage annotation pipeline to construct golden visual differences, followed by human verification to assess their correctness and completeness.
\subsection{Image Pair Collection}
\label{sec:image_pair_collection}
Each case in DiffBench consists of a reference image and a corresponding candidate image. The reference defines the target visual appearance, while the candidate to be compared is produced through MLLM-based reconstruction. We collect reference images from publicly available PDF documents and render their pages into images, spanning five domains: presentation slides, editorial publications, commercial materials, technical documents, and institutional documents. To curate visually rich and challenging examples, we use an MLLM-as-a-judge to assess each image based on document type, layout structure, typography, color composition, visual assets, information and visual density, reading-order complexity, reconstruction difficulty, and contribution to dataset diversity (more details and prompts are shown in \dbappendixref{sec:appendix_image_collection}). We retain high-scoring candidates and manually review them to ensure visual quality and diversity.

For candidate images, we use multiple frontier MLLMs to perform image-to-editable reconstruction for each reference image, producing naturally occurring reconstruction errors rather than manually injected perturbations. The generated HTML is rendered in a consistent browser environment, after which we manually remove failed reconstructions and pairs with insufficient visual discrepancy. We retain visually similar reference-candidate pairs with meaningful reconstruction-induced differences, including 46 hard cases with fewer and subtler discrepancies for evaluating fine-grained detection. Construction details are shown in \dbappendixref{sec:appendix_candidate_selection}.

 \begin{figure*}[t]
    \centering
    \includegraphics[width=0.95\textwidth]{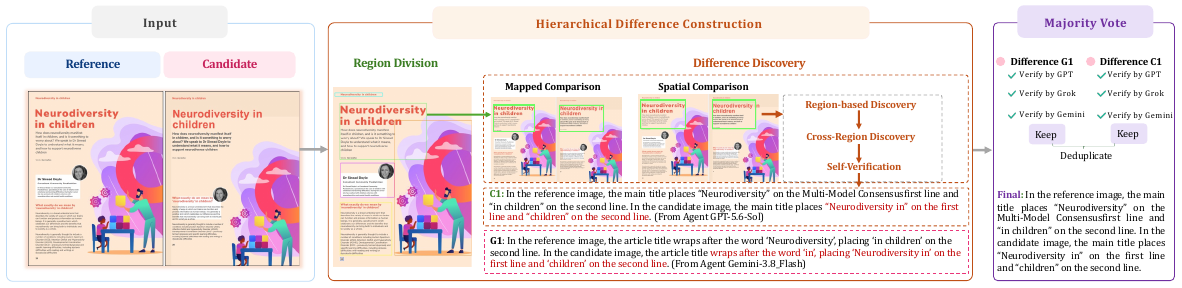}
    \vspace{-5pt}
    \caption{
\textbf{Overview of the DiffBench difference construction pipeline.}
Given a reference-candidate image pair, we first discover all visible elements of the reference image and then multiple agents perform hierarchical difference discovery through region-based inspection, cross-region reasoning, and fresh-context self-verification. The resulting difference candidates are independently verified by multiple MLLMs, retained through majority voting, and semantically deduplicated to produce the final golden differences.
}
    \label{fig:pipeline}
\end{figure*}

\subsection{Difference Construction}
\label{sec:difference_construction}
To construct comprehensive and reliable ground-truth visual differences, we develop an agentic annotation pipeline that decomposes complex visual comparison into complementary tasks (see \cref{fig:pipeline}). The pipeline comprises three stages: 1) \emph{element reference discovery}, which identifies fine-grained visual elements and establishes a shared, localized reference for subsequent difference discovery; 2) \emph{hierarchical difference discovery}, which examines discrepancies across page, region, and element levels to capture changes at appropriate granularities while reducing redundant descriptions; and (3) \emph{multi-model consensus and consolidation}, which verifies candidate differences through independent model judgments and merges overlapping findings into a coherent ground-truth set.

\paragraph{Element Reference Discovery. }
To support consistent multi-model annotation and fine-grained difference discovery, we first establish a shared element-level reference for each image. For each reference image, multiple MLLMs independently identify all the concrete and referable visual elements, including text blocks, images, illustrations, charts, icons, shapes, and fine-grained layout components such as dividers, rules, borders, and connectors. The outputs from these MLLMs are then semantically merged by a separate MLLM, which clusters mentions of the same physical element, removes duplicates, and assigns each cluster a canonical description. We then manually inspect all the resulting elements through their visualized bounding boxes, adding missing elements, removing incorrect entries, and correcting inaccurate descriptions or localizations. More details of prompts for discovering and localization can be found in \dbappendixref{sec:appendix_element_reference}.

\paragraph{Hierarchical Difference Construction.}
Visual difference detection should consider hierarchical visual structures rather than treating discrepancies as isolated element-level changes. Humans intuitionally often compare documents by first perceiving global composition, then inspecting local regions with spatial relationship and individual elements. Similarly, a single visual modification may propagate across multiple related elements within or across regions, resulting in discrepancies at different granularities. For example, enlarging a title may change its own appearance, alter text wrapping, shift surrounding elements, and eventually introduce overlap or clipping. Treating these consequences as independent differences can lead to redundant cascaded descriptions, while element-level comparison alone may miss the higher-level visual change.

Motivated by the inherent layouts of documents, we develop an agentic hierarchical difference discovery skill that leverages the nature of regions. To be more specific, complex documents naturally organize individual elements into coherent regions through spatial relationships, alignment, and reading order. Regions serve as an intermediate level between the whole page and individual elements, preserving contextual information while enabling fine-grained discrepancy localization. Moreover, region-level reasoning allows the agent to capture coherent visual changes at an appropriate granularity and reduce redundant cascaded differences caused by the same visual modification.

The agentic skill consists of three components. First, 1) \textbf{region division and mapping}: The agent constructs semantic regions from discovered elements, layout structures, alignment relationships, and reading order, and maps each region to its semantic counterpart in the candidate image. For each region, it generates two complementary comparison views: spatial comparison, where the reference region is placed at the same coordinates in both images to reveal changes in position, scale, and layout; and mapped comparison, where corresponding regions are aligned to compare content, appearance, and internal structures. 2) \textbf{region-based difference discovery}: based on these region-level visual representations, the agent inspects local regions, interactions among regions, and the overall page context to identify discrepancies at appropriate granularities. Instead of decomposing a single visual change into multiple downstream effects, the agent describes differences at the highest visually supported level. 3) \textbf{Fresh-context self-verification}: the agent revisits the original visual evidence and generated differences in a fresh context to refine the results by removing unsupported claims, recovering missed discrepancies, correcting inaccurate descriptions, and consolidating duplicate or cascaded findings. The skill prompt can be found in \dbappendixref{sec:appendix_hierarchical_difference}.

As aforementioned, to further improve coverage and reduce individual model bias, we instantiate multiple agents based on the above hierarchical difference discovery skill. Each agent independently inspects the image pair and generates difference candidates from its own visual reasoning process.

\paragraph{Multi-Model Consensus and Consolidation.}
To improve annotation reliability and reduce model-specific errors, we employ multiple MLLMs to independently verify and consolidate the discovered differences. Each verifier assesses whether a candidate difference is visually supported, and majority voting is used to filter out unsupported claims. Finally, a dedicated MLLM performs semantic deduplication and consolidation, merging equivalent descriptions to produce a consistent, non-redundant set of ground-truth differences (detailed prompts in \dbappendixref{sec:appendix_verification_consolidation}).

\subsection{Human Verification}\label{sec:gt_reliability}
As described above, we improve annotation reliability through cross-model consistency and manual inspection of element references,
followed by multi-model verification and consolidation of difference annotations. To further assess the correctness and completeness of
the generated ground truth, we randomly sample 100 image pairs with 2,573 differences for independent human verification. Annotators review generated ground truth to identify unsupported or incorrect descriptions and missed differences.
We report the proportion of erroneous annotations and the omission rate relative to human-identified differences, which are 1.2\% and 0.8\%, respectively. These low error and omission rates provide evidence of the accuracy and coverage of our ground-truth annotations.

\section{Evaluation Protocol}\label{sec:eval_protocol}

\subsection{Evaluation Dimensions}
To systematically assess visual differences, we define four complementary evaluation dimensions that capture different aspects and levels of document structure. Specifically, \emph{\textbf{Layout}} and \emph{\textbf{Relation}} characterize page-level organization and spatial relationships, while \emph{\textbf{Content Integrity}} and \emph{\textbf{Visual Properties}} focus on the semantic content and intrinsic appearance of visual elements. Each dimension is further divided into sub-dimensions: 1) \emph{\textbf{Layout}} captures global or page-level structural differences, comprising \emph{page geometry}, \emph{layout skeleton}, and \emph{global composition}; 2) \emph{\textbf{Relation}} captures spatial relationships between elements or between elements and their surrounding boundaries, comprising \emph{position}, \emph{alignment}, \emph{spacing}, \emph{topology}, and \emph{flow}; 3) \emph{\textbf{Content Integrity}} assesses the preservation of semantic content, comprising \emph{text \& data}, \emph{visual content}, \emph{symbols \& graphics}, and \emph{structured content}; 4) \emph{\textbf{Visual Properties}} assesses the intrinsic appearance and geometry of elements, comprising \emph{color \& appearance}, \emph{typography}, \emph{size \& shape}, and \emph{border \& effects}. This hierarchical taxonomy supports evaluation at both dimension and sub-dimension levels, enabling more detailed analysis of model capabilities and failure modes (detailed definition can be found in \dbappendixref{sec:appendix_subdimensions}).

In addition, to investigate models' ability to detect fine-grained visual discrepancies, we annotate each golden difference with one of three criticality levels based on its visual prominence and impact on the document: \textit{Major} (prominent changes with substantial visual impact), \textit{Medium} (noticeable but localized changes), and \textit{Minor} (subtle, fine-grained changes with limited visual impact).

\subsection{Evaluation Framework}
\paragraph{Dimension and Criticality Assignment.}
We use an MLLM-based annotator to assign dimension, sub-dimension, and criticality labels to golden differences, and dimension labels to model predictions (prompts can be found in \dbappendixref{sec:appendix_dimension_annotation}). Since a visual difference may affect multiple aspects of a document and is not necessarily atomic, we adopt multi-label tagging rather than enforcing mutually exclusive categories. For every assigned label, the annotator additionally provides a short rationale indicating which part of the difference supports that annotation. To assess annotation reliability, we conduct human verification on 100 randomly sampled image pairs, identifying only 0.2\% of annotations with dimension-boundary ambiguities , supporting the overall consistency and reliability of our dimension assignments.

\paragraph{Dimension-Conditioned Parsing.} During evaluation, we employ a text-only semantic parsing to assess free-form model predictions against annotated golden differences. Model predictions are first assigned dimension and sub-dimension labels using the same taxonomy. Since individual differences may contain multiple aspects, we assess predictions separately within each dimension, considering only the information relevant to that dimension. Rather than decomposing or rewriting compound differences into dimension-specific descriptions, we preserve their original text to avoid introducing additional noise. For each golden difference, the parser determines whether its dimension-specific aspects are fully and correctly captured by any model prediction, based on the affected elements and described changes. By restricting the task to dimension-conditioned textual interpretation, this procedure enables consistent evaluation across models without requiring additional visual reasoning or verification. More details and prompts can be found in \dbappendixref{sec:appendix_parsing}.

\paragraph{Strict Accuracy.}
For each golden difference $g$ associated with dimension $d$, we determine whether its dimension-specific aspects are fully
and correctly captured by the model predictions. We define Strict Accuracy for each dimension as:
\begin{equation}
\mathrm{Acc}_d =
\frac{1}{|G_d|}
\sum_{g \in G_d}
\mathbb{I}\big[\mathrm{Correct}(g,d)\big],
\end{equation}
where $G_d$ denotes the set of golden differences associated
with dimension $d$, and $\mathrm{Correct}(g,d)$ indicates
whether the relevant discrepancy is accurately identified
without errors.

\begin{table*}[t]
\centering
\scriptsize
\setlength{\tabcolsep}{1.8pt}
\renewcommand{\arraystretch}{1.12}
\setlength{\aboverulesep}{0.35ex}
\setlength{\belowrulesep}{0.45ex}
\setlength{\cmidrulesep}{0.35ex}
\setlength{\abovecaptionskip}{4pt}
\setlength{\belowcaptionskip}{0pt}
\caption{
\textbf{Visual difference detection performance across models.}
Strict Accuracy counts only fully correct identification of visual differences (here marked as Acc.).
Overall averages the four dimension scores equally. All scores are percentages.
Light blue highlights Overall;
\textcolor{DBBlue}{\textbf{blue boldface}} indicates the best
results overall, while \textbf{\underline{bold underlining}}
marks the best open-weight results.
\textcolor{DBGain}{\textbf{Green $\Delta$}}
indicates within-family improvements in percentage points.
}
\begin{tabular*}{\textwidth}{
    @{\extracolsep{\fill}}
    l
    >{\columncolor{DBOverallBg}}c
    *{4}{c}
    @{}
}
\toprule

\multirow{2}{*}{\textbf{Model}}
    & \textbf{Overall}
    & \textbf{Layout}
    & \textbf{Relation}
    & \textbf{Content Integrity}
    & \textbf{Visual Properties} \\

\cmidrule(lr){2-2}
\cmidrule(lr){3-3}
\cmidrule(lr){4-4}
\cmidrule(lr){5-5}
\cmidrule(lr){6-6}

    & Acc. $\uparrow$
    & Acc. $\uparrow$
    & Acc. $\uparrow$
    & Acc. $\uparrow$
    & Acc. $\uparrow$ \\

\midrule

\rowcolor{DBGroupBg}
\multicolumn{6}{l}{\textbf{Proprietary Models}} \\

GPT-6 Astra
    & \dbbest{52.76}
    & \dbbest{35.61}
    & \dbbest{54.63}
    & \dbbest{65.67}
    & \dbbest{55.11} \\

GPT-5.6-Sol
    & 41.96
    & 33.59
    & 42.24
    & 54.12
    & 37.90 \\

\textcolor{DBGain}{$\Delta$ vs.\ GPT-5.6-Sol}
    & \dbgain{+10.80}
    & \dbgain{+2.02}
    & \dbgain{+12.39}
    & \dbgain{+11.55}
    & \dbgain{+17.21} \\

\addlinespace[4pt]

Gemini 3.8 Flash
    & 22.83
    & 31.68
    & 8.80
    & 44.98
    & 5.85 \\

Grok 4.6
    & 20.69
    & 14.21
    & 8.51
    & 52.72
    & 7.31 \\

\midrule

\rowcolor{DBGroupBg}
\multicolumn{6}{l}{\textbf{Open-Weight Models}} \\

Kimi K3
    & \dbopen{21.64}
    & \dbopen{8.85}
    & \dbopen{29.91}
    & 40.88
    & 6.93 \\

Kimi K2.5
    & 11.07
    & 1.12
    & 3.96
    & 34.54
    & 4.66 \\

\textcolor{DBGain}{$\Delta$ vs.\ Kimi K2.5}
    & \dbgain{+10.57}
    & \dbgain{+7.73}
    & \dbgain{+25.95}
    & \dbgain{+6.34}
    & \dbgain{+2.27} \\

\addlinespace[4pt]

Qwen3.8-27B
    & 17.28
    & 6.49
    & 10.38
    & \dbopen{41.04}
    & 11.21 \\

DeepSeek-V4.1-Flash-1017
    & 15.09
    & 2.80
    & 11.33
    & 32.73
    & \dbopen{13.51} \\

\bottomrule
\end{tabular*}

\vspace{-2pt}

\label{tab:main_results}
\end{table*}

\subsection{Data Statistics}
\label{sec:data_statistics}
Consequently, as shown in \cref{fig:teaser}, DiffBench comprises 578 image pairs with 12,267 annotated visual differences. The reference images span five real-world document domains: editorial publications (285 cases, 49.3\%), presentation slides (122, 21.1\%), commercial materials (89, 15.4\%), institutional documents (42, 7.3\%), and technical documents (40, 6.9\%), covering diverse document structures, visual styles, and information densities.

Across the four evaluation dimensions, the 12,267 golden differences yield 16,231 dimension assignments due to multi-label annotation. Specifically, \emph{Visual Properties}, \emph{Relation}, \emph{Content Integrity}, and \emph{Layout} contain 6,552, 6,345, 2,441, and 893 assignments, respectively. We additionally report \emph{pair coverage}, defined as the proportion of image pairs containing at least one difference in a given dimension, reaching 99.0\%, 98.4\%, 85.8\%, and 64.5\%, respectively. The relatively fewer Layout annotations partly reflect their coarser, page-level granularity compared with element-level differences, while still covering 373 of the 578 image pairs.

Beyond the diversity of difference types, DiffBench also captures varying levels of comparison difficulty. The number of differences per image pair varies substantially: 7.6\% contain fewer than 10 differences, 33.2\% contain 10--19, 46.4\% contain 20--29, and 12.8\% contain 30 or more. To further assess models' ability to detect fine-grained discrepancies, we curate a subset of 46 hard cases where the reference and candidate images are highly similar, differing only in a small number of fine-grained visual details. Together, these statistics highlight both the diversity of source documents and the heterogeneous, naturally co-occurring discrepancies captured by DiffBench. Qualitative examples of DiffBench are provided in \dbappendixref{sec:qual_exam}.

\section{Experiment Setup}\label{sec:experiments}
\textbf{Construction.} We employ multiple frontier MLLMs across the DiffBench construction. For \emph{candidate image construction}, Gemini-3.1-Pro-Preview~\cite{gemini31_pro}, GPT-5.5~\cite{gpt55}, GPT-5.6 Sol~\cite{gpt56_sol}, Grok-4.3~\cite{grok43}, and Qwen3.5-122B-A10B~\cite{qwen35_122b} independently perform image-to-code reconstruction (prompts in \dbappendixref{sec:appendix_candidate_selection}). For \emph{element reference discovery}, GPT-5.6 Sol~\cite{gpt56_sol}, Gemini-3.8-Flash~\cite{gemini38_flash}, and Grok-4.6~\cite{grok46} independently identify visual elements, followed by Gemini-3.8-Flash~\cite{gemini38_flash} for reference consolidation and localization due to strong grounding capability. All resulting element references are manually inspected and corrected. For \emph{hierarchical difference discovery}, the same three models independently operate as agents with high reasoning effort and shared task instructions. Their candidate differences are subsequently cross-verified through majority voting, followed by GPT-5.6 Sol~\cite{gpt56_sol} for semantic deduplication and final consolidation (prompts in \dbappendixref{sec:appendix_element_reference}--\ref{sec:appendix_verification_consolidation}). For \emph{golden dimension annotation}, GPT-5.6 Sol~\cite{gpt56_sol} assigns dimension and sub-dimension labels using multi-label tagging, with a randomly sampled subset manually inspected for annotation correctness (prompts in \dbappendixref{sec:appendix_dimension_annotation}).

\noindent\textbf{Evaluation.} For \emph{prediction dimension annotation},
GPT-5.6 Sol~\cite{gpt56_sol} assigns dimension and sub-dimension labels to model predictions using the same taxonomy and annotation guidelines. The dimension-wise semantic parsing is also performed by
GPT-5.6 Sol~\cite{gpt56_sol} (prompts in \dbappendixref{sec:appendix_parsing}).

\section{Results \& Analysis}

\subsection{Main Results}
We evaluate eight frontier models, including GPT-6 Astra~\cite{gpt6_astra}, GPT-5.6 Sol~\cite{gpt56_sol}, Gemini-3.8-Flash~\cite{gemini38_flash}, Grok-4.6~\cite{grok46}, Qwen-3.8-27B~\cite{qwen38_27b}, Kimi-K3~\cite{kimi_k3}, Kimi-K2.5~\cite{kimi_k25}, and DeepSeek-V4.1-Flash-1017~\cite{deepseekai2026deepseekv41flash}. As shown in \cref{tab:main_results}, GPT-6 Astra achieves the highest Strict Accuracy across all four dimensions, with an overall average of 52.76\%. Compared with GPT-5.6 Sol, Astra improves substantially in most dimensions, particularly \textit{Visual Properties} (+17.21) and \textit{Relation} (+12.39). However, \textit{Layout} remains challenging even for the strongest model, with Astra achieving only 35.61\% Strict Accuracy. Beyond the GPT family, Kimi also demonstrates clear within-family progress, with Kimi K3 improving most on \textit{Relation} (+25.95), but only modestly on \textit{Visual Properties} (+2.27). These improvements across two model families suggest that DiffBench can effectively capture performance gains across model generations.
 \begin{figure*}[htbp]
    \centering
    \includegraphics[width=\textwidth]{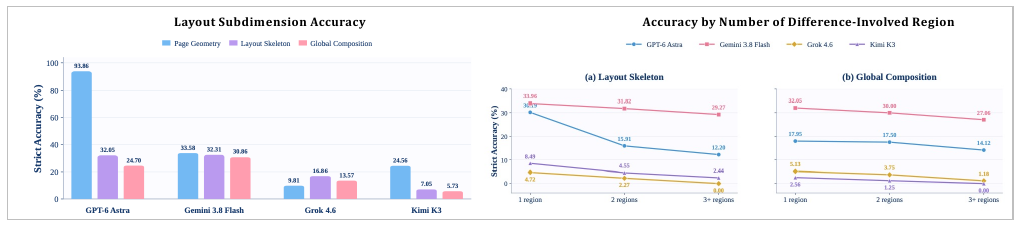}
    \caption{\textbf{Sub-dimension analysis of \textit{Layout}.}
\textbf{Left:} Accuracy across the three layout sub-dimensions for representative models.
\textbf{Right:} Accuracy on \textit{Layout Skeleton} and \textit{Global Composition} grouped by the number of regions involved in each difference.
    }
    \vspace{-10pt}
    \label{fig:subdimension_layout}
\end{figure*}

 \begin{figure*}[tbhp]
    \centering
    \includegraphics[width=\textwidth]{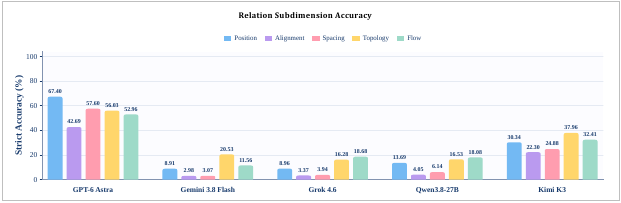}
    \caption{\textbf{Sub-dimension analysis of \textit{Relation}.}
Accuracy across five relation sub-dimensions for representative models, with \textit{Alignment} consistently showing the lowest performance.}
    \vspace{-5pt}
    \label{fig:subdimension_relation}
\end{figure*}

Across models, \textit{Content Integrity} consistently achieves the highest Strict Accuracy, while the other dimensions remain more challenging. For example, Grok 4.6, Gemini-3.8-Flash, and Kimi K3 achieve 40.88--52.72\% on \textit{Content Integrity}, but only 5.85--7.31\% on \textit{Visual Properties}. Despite similar overall Accuracy (20.69--22.83\%), they exhibit different strengths: Kimi K3 leads on \textit{Relation} (29.91\%), Grok 4.6 on \textit{Content Integrity} (52.72\%), and Gemini-3.8-Flash on \textit{Layout} (31.68\%). DeepSeek-V4.1-Flash-1017 achieves 15.09\% overall, with particularly low \textit{Layout} Accuracy (2.80\%) but the best \textit{Visual Properties} performance among open-weight models (13.51\%). We suggest the gap is because \textit{Content Integrity} mainly involves identifying changes in object-level presence, whereas \textit{Layout} and \textit{Relation} require multi-region comparisons, and \textit{Visual Properties} demands finer-grained differences of object-level appearance.

\subsection{Deep Analysis \& Findings}
We further examine model performance at the sub-dimension level, focusing on \textit{Layout} and \textit{Relation}, investigate models' ability to detect fine-grained visual differences, and analyze the impact of localization guidance on detection performance. Additional sub-dimension analyses are provided in \dbappendixref{sec:appendix_add_subdimension}.

 \begin{figure*}[htbp]
    \centering
    \includegraphics[width=\textwidth]{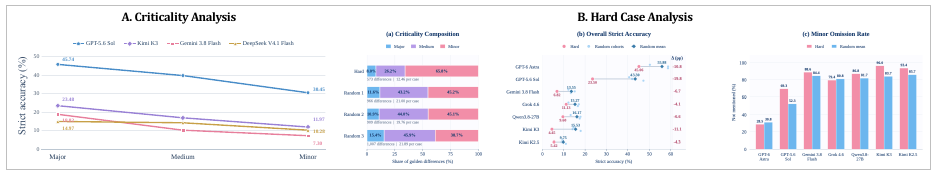}

\caption{
\textbf{Fine-grained difference detection analysis.}
\textbf{(A)} Accuracy across Major, Medium, and Minor differences, showing decreasing performance on less prominent discrepancies.
\textbf{(B)} Comparison of 46 curated hard cases with three equally sized random subsets: (a) criticality composition, (b) overall Accuracy across models, and (c) Minor difference omission rates.
}

\vspace{-9pt}
    \label{fig:hard_case_anlysis}
\end{figure*}

\subsubsection{Sub-dimension Analysis}

\paragraph{Layout.}
In terms of \textit{Layout}, as shown in \cref{fig:subdimension_layout}, \textbf{\textit{performance on \textit{Layout} is largely driven by \textit{Page Geometry}, while \textit{Layout Skeleton} and \textit{Global Composition} remain challenging.}} It is especially evident for GPT-6 Astra~\cite{gpt6_astra}, which achieves 93.86\% Strict Accuracy on \textit{Page Geometry}, but only 32.05\% and 24.70\% on the other two sub-dimensions. We attribute this gap to their different spatial scopes: page geometry mainly involves direct page-level properties such as dimensions and aspect ratio, and can often be determined through relatively direct comparisons of the page as a whole, whereas layout skeleton and global composition require integrating relationships across multi-regions.

To further test this hypothesis, we group \textit{Layout Skeleton} and \textit{Global Composition} differences by the number of involved regions using the region information retained during construction. Strict Accuracy generally decreases as more regions are involved, with a particularly clear drop for GPT-6 Astra~\cite{gpt6_astra}, suggesting that multi-region integration is a major source of difficulty in layout difference detection. Gemini-3.8-Flash~\cite{gemini38_flash}, in contrast, shows relatively balanced performance across layout sub-dimensions. Overall, these results suggest that the difficulty of layout difference detection increases with the number of regions, especially in layout skeleton and global composition detection.

\paragraph{Relation.}
As shown in \cref{fig:subdimension_relation}, \textbf{\textit{Alignment} is consistently the most challenging relation sub-dimension across models.} Alignment requires precise comparison of shared edges, centers, axes, or baselines across elements, making it particularly sensitive to subtle spatial deviations. Notably, this bottleneck persists even for GPT-6 Astra~\cite{gpt6_astra} despite its substantial gains on other relation types. For most other models, \textit{Topology} and \textit{Flow} are considerably easier than alignment, suggesting that models are better at recognizing more salient structural relationships, such as containment, overlap, or reflow, than precise geometric correspondence between elements.

\subsubsection{Fine-Grained Differences Detection}
To investigate models' ability to detect fine-grained visual differences, we analyze performance across different criticality levels and further examine challenging cases involving highly similar document pairs. \textbf{\textit{Generally, the persistent difficulty of detecting fine-grained visual differences, particularly when discrepancies are sparse and embedded in highly similar document images.}}

\paragraph{Impact of Difference Criticality.}
We group golden differences by their annotated criticality (\textit{Major}, \textit{Medium}, and \textit{Minor}) and compute Strict Accuracy as the proportion of fully and correctly identified differences within each group. As shown in \cref{fig:hard_case_anlysis}(A), Strict Accuracy consistently decreases from \textit{Major} to \textit{Minor} across the evaluated models. For example, GPT-5.6 Sol~\cite{gpt56_sol} drops from 45.74\% to 30.45\%, while Kimi K3~\cite{kimi_k3} declines from 23.48\% to 11.97\%. Similar trends are observed for Gemini-3.8-Flash~\cite{gemini38_flash} and DeepSeek-V4.1-Flash-1017~\cite{deepseekai2026deepseekv41flash}. These results suggest that even relatively strong models struggle to identify low-criticality discrepancies.

\paragraph{Hard Case Analysis.}
To further examine this challenge, we evaluate 46 curated hard cases in which reference and candidate images are highly similar with sparse differences. We compare them with three non-overlapping random subsets, each containing 46 image pairs. As shown in \cref{fig:hard_case_anlysis}(B), hard cases contain substantially fewer differences per pair and a higher proportion of \textit{Minor} differences. Correspondingly, models achieve lower Strict Accuracy, with particularly large drops for GPT-5.6 Sol~\cite{gpt56_sol}, Kimi K3~\cite{kimi_k3}, and GPT-6 Astra~\cite{gpt6_astra}. We additionally measure the omission rate, defined as the proportion of golden differences entirely absent from model predictions. Unlike Strict Accuracy, partially identified or incorrectly described differences are not necessarily counted as omissions. The omission rate for \textit{Minor} differences increases for most models on hard cases, further indicating their difficulty in detecting subtle discrepancies. Additional element-level analysis in \dbappendixref{sec:addition_subtle_anlysis} reveals similarly limited coverage of fine-grained changes.

\subsubsection{Localization Guidance Improves Difference Detection}
To investigate whether localization contributes to the difficulty of visual difference detection, we provide models with element-level bounding boxes from golden annotations indicating relevant regions, while keeping the original image pairs, task instructions, and evaluation protocol unchanged. Providing localization cues consistently improves Accuracy across all four dimensions and evaluated models. Notably, GPT-6 Astra and GPT-5.6 Sol achieve substantial improvements on \textit{Layout} (+10.26 and +10.15, respectively), while GPT-5.6 Sol also gains +8.41 on \textit{Visual Properties}. The results suggest that identifying relevant visual elements is an important challenge in the task, although localization alone does not fully resolve the need for fine-grained visual comparison. (More details in \dbappendixref{sec:appendix_localization})

\section{Conclusion}

We introduce DiffBench, a benchmark for visual difference detection in complex real-world documents, comprising 578 image pairs across five document types and 12,267 verified visual differences. We further establish the evaluation protocol to assess predictions. Experiments demonstrate that DiffBench can track model progress across successive GPT and Kimi generations, while revealing persistent challenges in visual difference detection. Models perform better on content discrepancies than on precise spatial relationships, visual properties, and complex layouts. Further analyses highlight the difficulty of detecting fine-grained differences. DiffBench serves as a testbed for understanding and advancing fine-grained visual difference detection in complex documents. Nevertheless, its current scale is limited by the computational cost of generating reconstruction pairs and the effort required for detailed annotation and human verification. We will publicly release the dataset and code to facilitate future research and enable the community to further scale and diversify the benchmark.

{
    \small
    \bibliographystyle{ieeenat_fullname}
    \bibliography{main}
}
\appendix

\clearpage
\setcounter{page}{1}
\setcounter{figure}{0}
\setcounter{table}{0}
\renewcommand{\thefigure}{A\arabic{figure}}
\renewcommand{\thetable}{A\arabic{table}}
\maketitlesupplementary

\section{Impact of Difference Feedback on Vision-to-Code}
\label{sec:appendix_impact_v2c}

\paragraph{Task.}
To investigate the impact of visual difference detection on downstream vision-to-code refinement, we conduct an image-to-HTML reconstruction experiment on 50 document cases using the backbone Qwen3.8-27B~\cite{qwen38_27b}. Given a reference image, the backbone generates an initial HTML reconstruction, which is rendered into an image. During refinement, the backbone takes the reference image, current rendered image, and existing HTML code as input to generate revised HTML code.

\paragraph{Experimental Settings.}
Starting from the same initial HTML reconstruction, we compare three settings: (1) \textbf{No Diff}, where Qwen3.8-27B~\cite{qwen38_27b} revises HTML without explicit difference feedback; (2) \textbf{Strong Diff}, where GPT-6 Astra~\cite{gpt6_astra} provides textual descriptions of visual discrepancies; and (3) \textbf{Weak Diff}, where feedback is generated by DeepSeek-V4.1-Flash-1017~\cite{deepseekai2026deepseekv41flash}. All settings undergo two refinement rounds. In each round, the current HTML is rendered, and the two Diff settings generate updated difference descriptions by comparing the rendered image with the reference. Qwen then revises the HTML using the available feedback. Both feedback models use the same difference prediction prompt as in our main evaluation, while Qwen3.8-27B~\cite{qwen38_27b} follows identical refinement instructions across all settings, differing only in the provided feedback.

\paragraph{Results.}
We evaluate reconstruction fidelity after two refinement rounds using SSIM and LPIPS. As shown in Table~\ref{tab:appendix_diff_impact_v2c}, both Diff settings outperform No Diff, demonstrating the benefit of explicit difference feedback for vision-to-code refinement. Strong Diff achieves the best results (0.5992 SSIM and 0.5265 LPIPS), followed by Weak Diff (0.5294 and 0.5988), while No Diff performs worst (0.4421 and 0.6791). These results show that difference feedback improves reconstruction quality, while its effectiveness also depends on the quality of the detected differences. This further highlights the importance of systematically evaluating visual difference detection capabilities, as assessed by DiffBench, for downstream vision-to-code applications.

\begin{table}[tbhp]
\centering
\caption{
\textbf{Impact of difference feedback on image-to-HTML reconstruction.}
Results are reported on 50 document cases after two refinement rounds.
}
\label{tab:appendix_diff_impact_v2c}
\small
\setlength{\tabcolsep}{12pt}
\renewcommand{\arraystretch}{1.15}
\begin{tabular}{lcc}
\toprule
\textbf{Setting} & \textbf{SSIM} $\uparrow$ & \textbf{LPIPS} $\downarrow$ \\
\midrule
No Diff & 0.4421 & 0.6791 \\
Weak Diff (DeepSeek) & 0.5294 & 0.5988 \\
Strong Diff (GPT-6) & \textbf{0.5992} & \textbf{0.5265} \\
\bottomrule
\end{tabular}
\end{table}

\section{Additional Details of DiffBench Construction}\label{sec:appendix_data_details}

\subsection{Details of Reference Image Collection}\label{sec:appendix_image_collection}
We collect diverse real-world documents, including presentation slides, editorial publications, commercial materials, institutional documents, and technical documents. Since presentation slides differ substantially from other document pages in their composition and design conventions, we perform selection separately for presentation slides and other documents.

Specifically, we design two MLLM-based selection prompts tailored to these two sources. For document pages, the MLLM characterizes each candidate according to properties such as document type, layout structure, color palette, typography, visual assets, information density, reading-order complexity, and reconstruction difficulty (\textbf{the prompt is shown in \cref{fig:appendix_prompt_pdf_selection}}). For presentation slides, we additionally consider slide-specific characteristics such as slide function, presentation style, information hierarchy, diagrams, charts, screenshots, shape treatments, and slide composition (\textbf{the prompt is shown in \cref{fig:appendix_prompt_ppt_selection}}).

Based on these structured visual characteristics, the MLLM assigns each candidate a diversity score from 1 to 5 together with a recommendation on whether it should be retained. We shortlist all candidates with a diversity score of 4 or above and subsequently conduct manual review to remove low-quality, redundant, or unsuitable samples while maintaining diversity across document types, layouts, and visual styles. This process results in 578 high-quality and visually diverse reference images, which form the reference set of DiffBench.

\subsection{Details of Candidate Image Collection}
\label{sec:appendix_candidate_selection}
For each reference, the model is provided with the page screenshot, its original dimensions, and the available visual assets extracted from the source PDF for better reconstruction. We instruct the model to reproduce the reference as a single self-contained HTML file, with explicit constraints on page geometry, layout construction, typography, asset placement, and visual styling. The generated HTML is then rendered under a consistent browser environment to obtain the candidate image. \textbf{The complete reconstruction prompt is shown as \cref{fig:appendix_prompt_candidate_reconstruction}.}

Since different models may produce highly similar reconstructions for the same reference, retaining all outputs would introduce substantial redundancy into the benchmark. We therefore compare candidate images associated with the same reference and remove visually redundant reconstructions while preserving outputs that exhibit distinct reconstruction errors. After this filtering process, we retain 578 candidate images for constructing the final reference-candidate pairs.

\subsection{Element Reference Discovery}
\label{sec:appendix_element_reference}

\paragraph{Element Inventory Guidelines.}
We control annotation granularity to avoid excessive fragmentation or overly coarse grouping. Contiguous paragraphs are treated as single elements, and embedded images are not decomposed into their internal contents. Abstract regions, whitespace, and invisible grouping containers are excluded. We additionally require a dedicated inspection for subtle structural lines, such as dividers, separators, underlines, and connectors, which may otherwise be overlooked. Each model outputs concise textual element descriptions without coordinates, categories, or confidence scores. \textbf{The discovery prompts are provided in \cref{fig:appendix_prompt_element_inventory}}.

\paragraph{Semantic Merging Constraints.}
Before merging, the three element inventories are anonymized and assigned temporary member IDs. Descriptions are merged only when they refer to the same physical visible element. Repeated instances, adjacent but distinct elements, and parent-child elements must remain separate. The merger is prohibited from introducing elements absent from the original inventories. \textbf{The semantic merging prompt is provided in \cref{fig:appendix_prompt_element_merge}.}

\paragraph{Element Localization.}
The merged element set remains fixed during localization: elements cannot be added, removed, merged, split, or renamed. Each element receives one of three statuses: \texttt{located}, \texttt{not\_found}, or \texttt{ambiguous}. Successfully localized elements are assigned bounding boxes in normalized coordinates $[y_{\min}, x_{\min}, y_{\max}, x_{\max}]$ on a $0$--$1000$ scale. \textbf{The localization prompt is provided in \cref{fig:appendix_prompt_element_localization}.}

\subsection{Agentic Hierarchical Difference Discovery}
\label{sec:appendix_hierarchical_difference}

\textbf{We provide the complete agentic skill specification in \cref{fig:appendix_hierarchical_difference_skill}}, including detailed instructions for region division and mapping, hierarchical
difference discovery, and fresh-context self-verification. The same skill is applied independently across all three agents to ensure a consistent annotation procedure.

\subsection{Multi-Model Verification and Consolidation}
\label{sec:appendix_verification_consolidation}

\paragraph{Verification Criteria.}
Each candidate difference is independently assessed using the reference-candidate images and relevant element references. A candidate is retained if at least two of the three verifiers return \texttt{keep}. Verifiers are instructed to assess only whether the proposed difference is visually supported, without correcting, merging, or introducing additional discrepancies. \textbf{The prompt is shown in \cref{fig:appendix_difference_verification_prompt}.}

\paragraph{Consolidation Constraints.}
Final consolidation operates solely on textual descriptions without re-examining the images. Only semantically equivalent descriptions referring to the same visual element and underlying change are grouped, while distinct discrepancies remain separate. For each group, the most precise existing description is selected without rewriting or introducing new information. The resulting representatives form the final golden difference set. \textbf{The prompt is shown as \cref{fig:appendix_prompt_final_difference_merge}.}

\section{Details of Evaluation Protocol}
\label{sec:appendix_evaluation}

\subsection{Definition of Sub-dimensions}
\label{sec:appendix_subdimensions}
The definition of each dimension and corresponding sub-dimensions is shown as \cref{tab:appendix_add_dimension_taxonomy}.

\subsection{Details of Dimension Annotation}
\label{sec:appendix_dimension_annotation}
To avoid excessive tagging, the annotator follows an explicit-evidence principle: a dimension is assigned only when the corresponding aspect is
directly described in the golden difference, rather than being a potential
downstream consequence. We further distinguish intrinsic visual changes from
semantic content loss. For example, changes in size, typography, or framing
alone are treated as visual properties, while \textit{Content Integrity} is
assigned when semantic content is explicitly missing, clipped, truncated,
obscured, or otherwise inaccessible. \textbf{The complete annotation prompts for dimension and sub-dimension are shown in \cref{fig:appendix_prompt_dimension_annotation} and \cref{fig:appendix_prompt_subdimension_annotation} respectively.}

\subsection{Evaluation Parsing}\label{sec:appendix_parsing}
\textbf{The evaluation parsing prompt is shown as \cref{fig:appendix_prompt_evaluation_parsing}.}

\subsection{Details of Evaluated Model Prediction}
\textbf{We use a unified prompt for all evaluated models to predict visual differences, as shown in \cref{fig:appendix_prompt_model_prediction}.}
Given a reference-candidate image pair, each model is instructed to identify all reliably visible differences across the complete images. The prompt provides guidance on Layout, Relation, Content Integrity,
and Visual Properties without prescribing an inspection order or requiring dimension labels in the output. Each distinct difference is reported as a concise, non-redundant description that identifies the affected element or region and explicitly contrasts its reference and candidate conditions. Predictions are returned in a standardized JSON format.

\begin{figure*}[tbhp]
    \centering
    \includegraphics[width=1.0\textwidth]{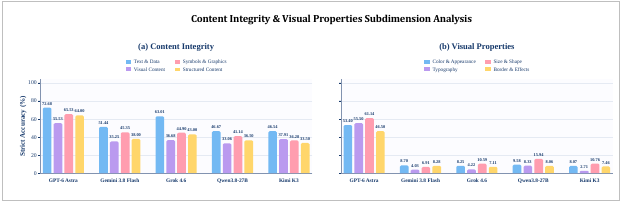}
    \caption{\textbf{Sub-dimension analysis of Content Integrity and Visual Properties.}
Left: Strict Accuracy across Text \& Data, Visual Content, Symbols \& Graphics, and Structured Content. Right: Strict Accuracy across Color \& Appearance, Typography, Size \& Shape, and Border \& Effects.}
    \label{fig:appendix_subdimension}
\end{figure*}

 \begin{figure*}[tbhp]
    \centering
    \includegraphics[width=\textwidth]{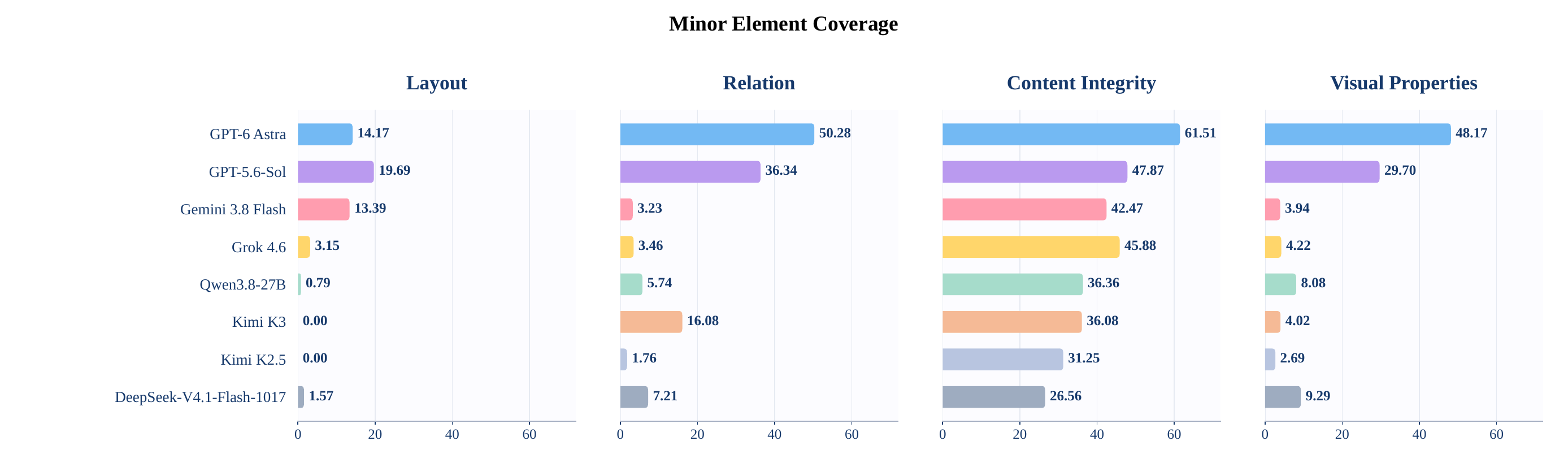}
    \caption{\textbf{Minor Element Coverage.}
Coverage of unique elements involved in Minor Elements Mentioned in Golden Difference across four evaluation dimensions for representative models.}
    \label{fig:minor_elmenent_coverage}
\end{figure*}

\section{Qualitative examples of DiffBench}\label{sec:qual_exam}
\begin{figure*}[tbhp]
    \centering
    \includegraphics[width=1.0\textwidth]{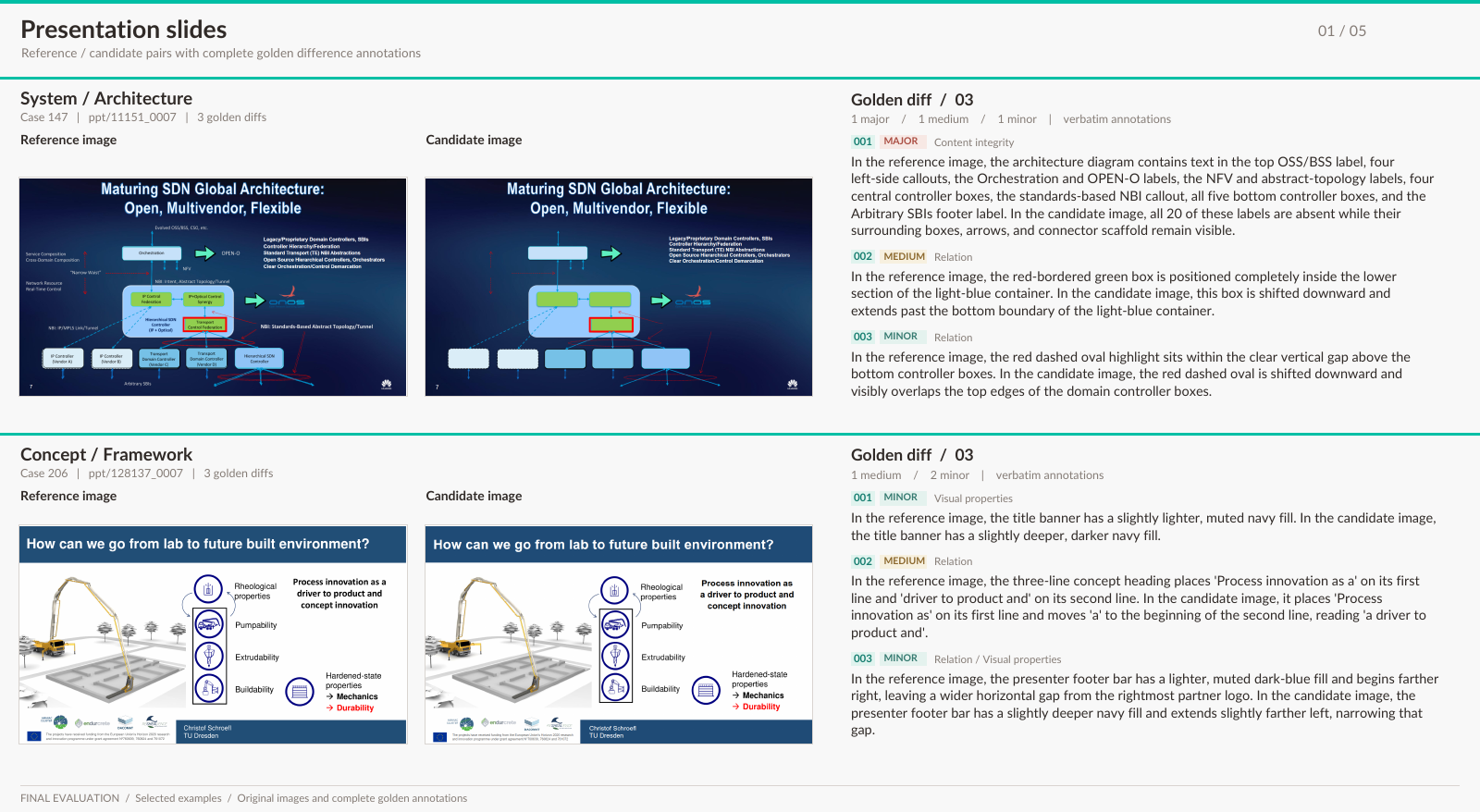}
    \caption{\textbf{Qualitative examples of Presentation Slides in DiffBench.}}
    \label{fig:appendix_slides_example}
\end{figure*}

\begin{figure*}[tbhp]
    \centering
    \includegraphics[width=1.0\textwidth]{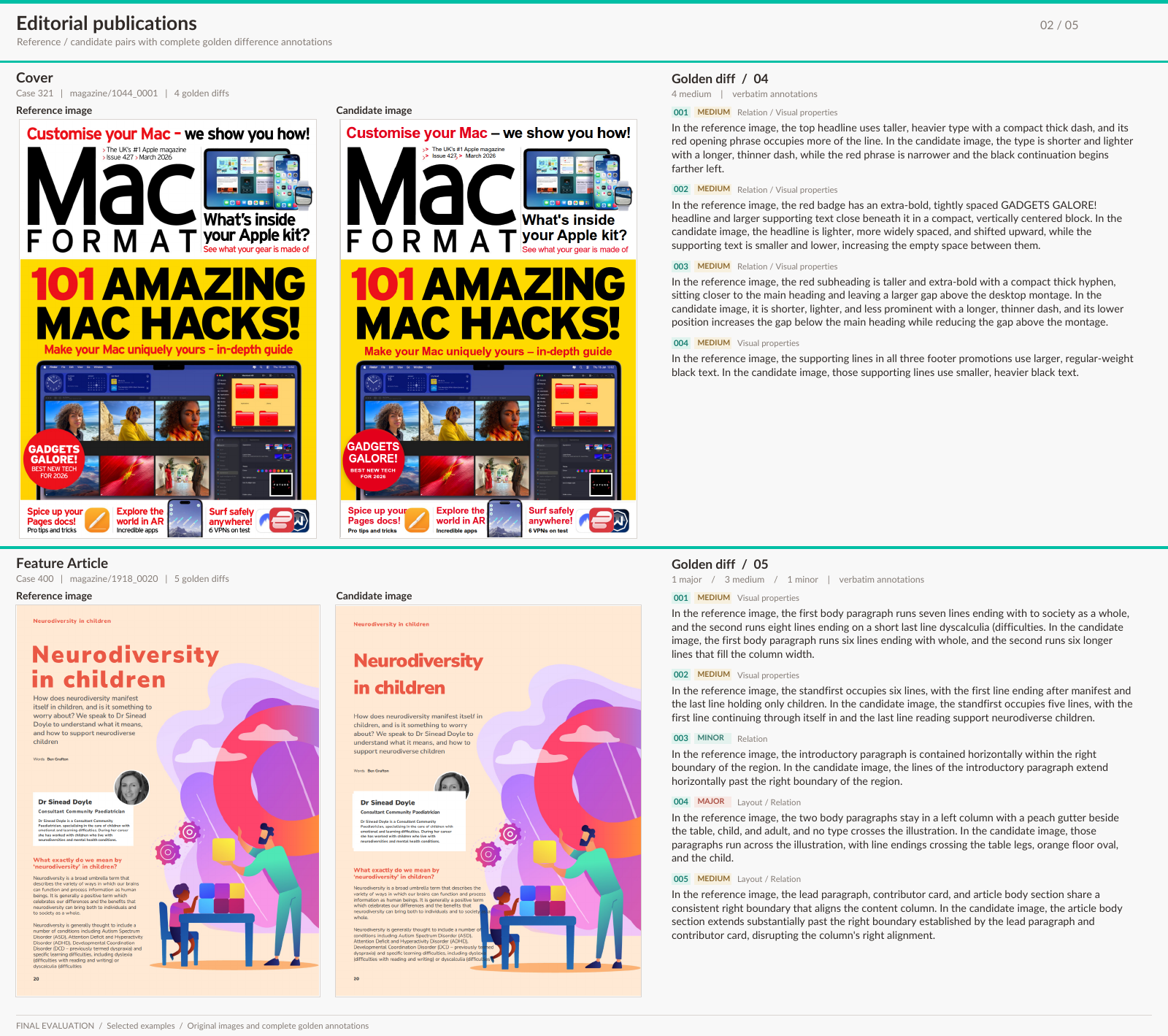}
    \caption{\textbf{Qualitative examples of Editorial Publications in DiffBench.}}
    \label{fig:appendix_editorial_example}
\end{figure*}

\begin{figure*}[tbhp]
    \centering
    \includegraphics[width=1.0\textwidth]{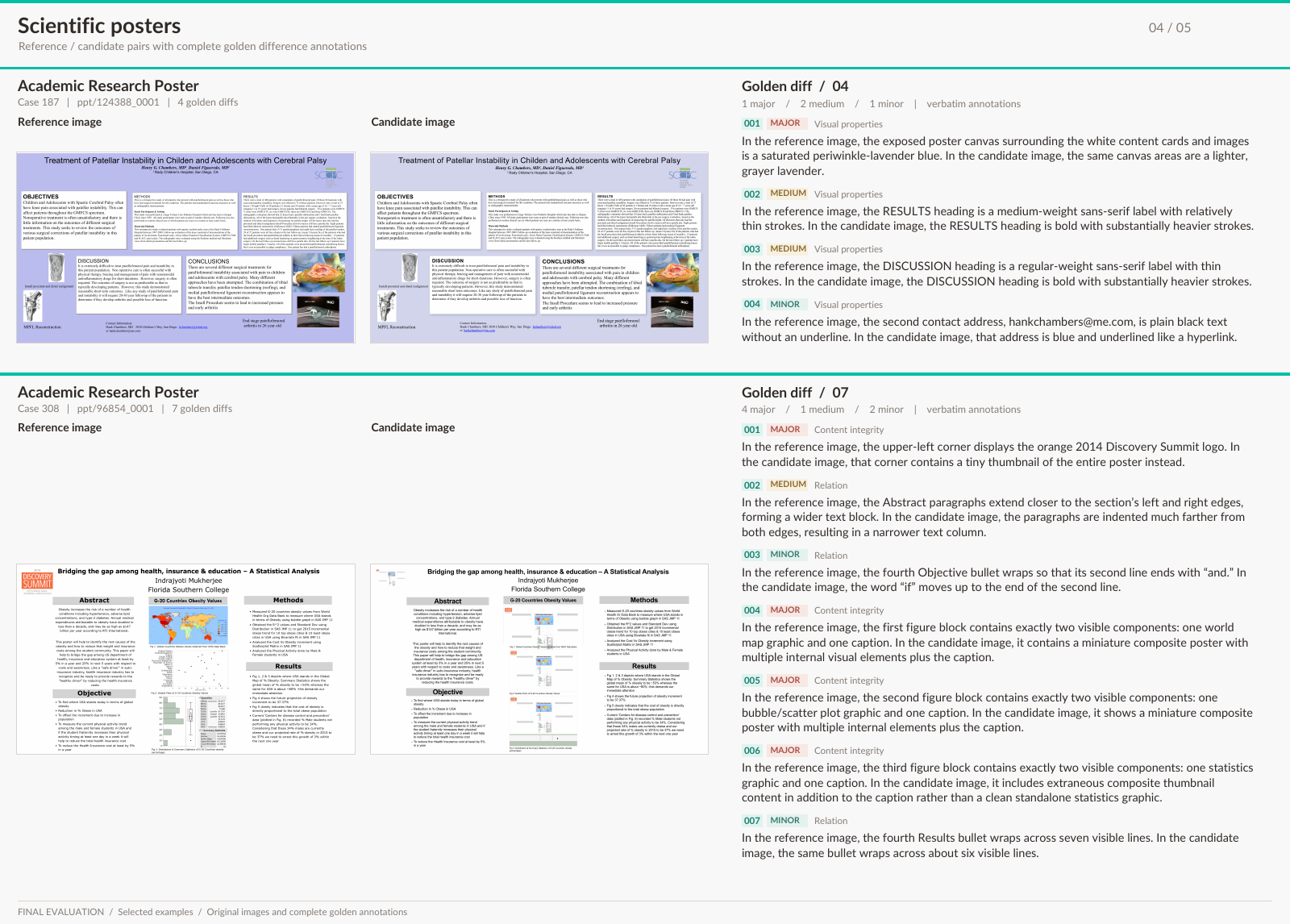}
    \caption{\textbf{Qualitative examples of Scientific Posters in DiffBench.}}
    \label{fig:appendix_science_example}
\end{figure*}

\begin{figure*}[tbhp]
    \centering
    \includegraphics[width=1.0\textwidth]{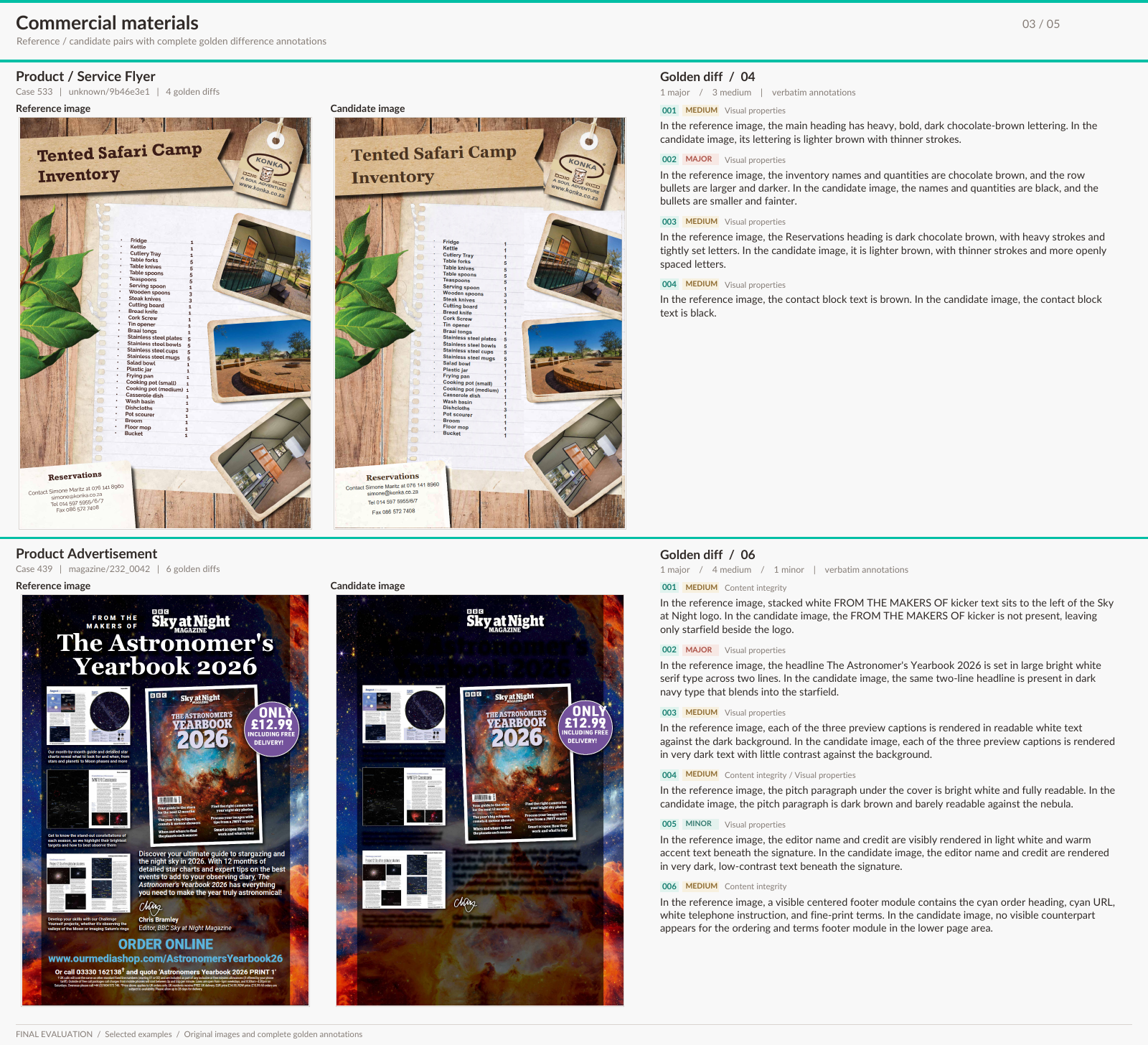}
    \caption{\textbf{Qualitative examples of Commercial Materials in DiffBench.}}
    \label{fig:appendix_commercial_example}
\end{figure*}

\begin{figure*}[tbhp]
    \centering
    \includegraphics[width=1.0\textwidth]{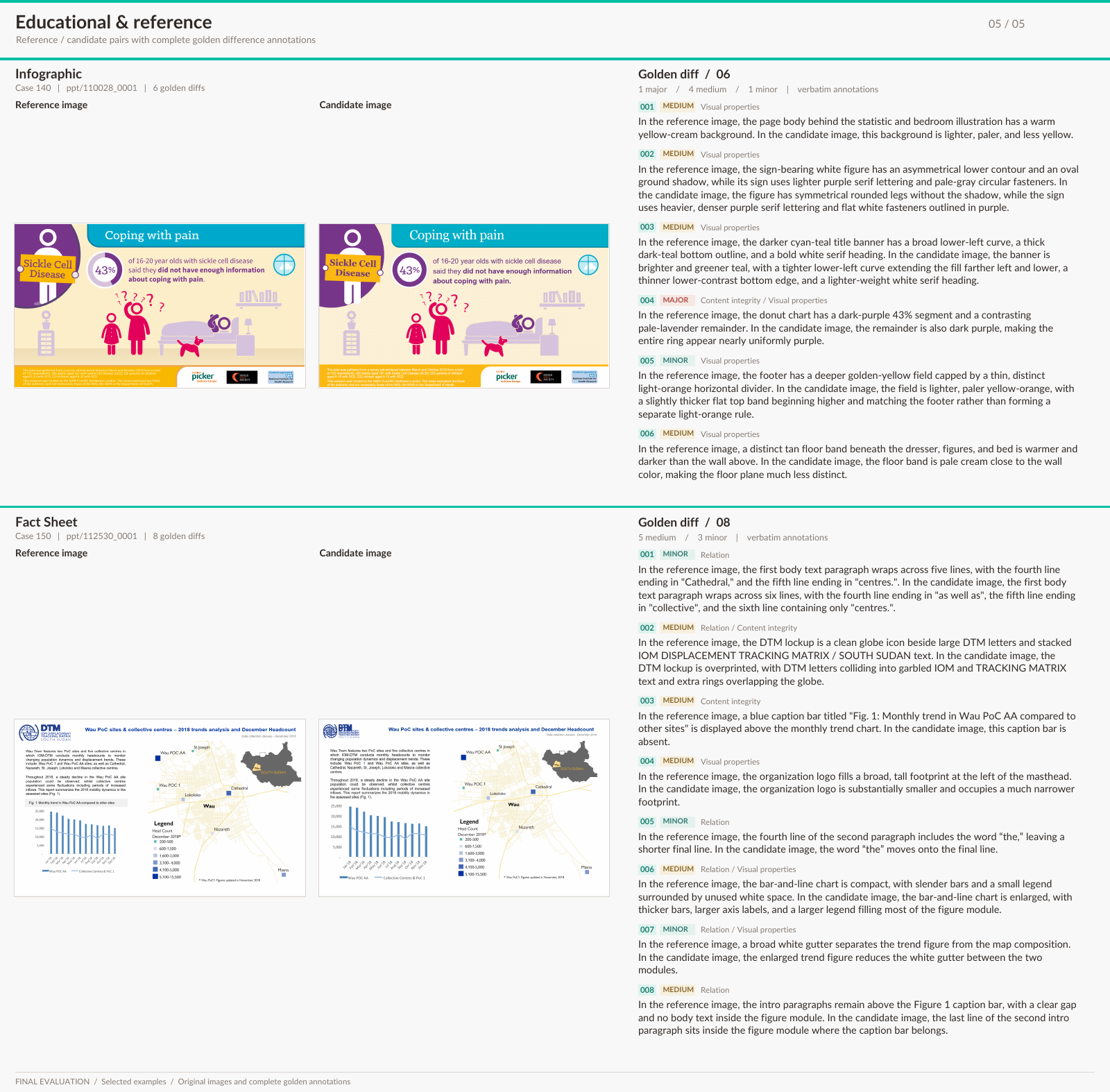}
    \caption{\textbf{Qualitative examples of Educational Resources in DiffBench.}}
    \label{fig:appendix_edu_example}
\end{figure*}

In this section,  we provide qualitative examples spanning five image categories including presentation slides~\cref{fig:appendix_slides_example}, editorial publications~\cref{fig:appendix_editorial_example}, commercial materials~\cref{fig:appendix_commercial_example}, scientific posters~\cref{fig:appendix_science_example}, and educational resources~\cref{fig:appendix_edu_example}. Each example pairs a reference image with a candidate image and gold-standard difference annotations, highlighting discrepancies in content integrity, visual property and relation.

\section{Additional Analysis of Evaluation Results}\label{sec:appendix_add_analysis}

\subsection{Additional Subdimension Analysis}\label{sec:appendix_add_subdimension}

\paragraph{Content Integrity and Visual Properties.}
As shown in \cref{fig:appendix_subdimension}, \textit{Text \& Data} is generally the strongest Content Integrity sub-dimension across models, suggesting that explicit textual and numerical discrepancies are easier to identify than changes in visual or structured content. In contrast, \textit{Visual Content} is relatively challenging for most models, indicating greater difficulty in comparing semantic changes in images and illustrations.

A substantially different pattern emerges for \textit{Visual Properties}. Except for GPT-6 Astra~\cite{gpt6_astra}, all models perform poorly across nearly every sub-dimension, with Strict Accuracy mostly remaining below 16\%. This broad degradation suggests that the difficulty is not confined to a particular property type, but reflects a more general weakness in fine-grained appearance comparison. Among these properties, \textit{Size \& Shape} is often relatively easier, whereas typography remains particularly difficult for several models.

\subsection{Sensitivity to Subtle Visual Differences}\label{sec:addition_subtle_anlysis}
To examine whether models can attend to fine-grained visual details, we measure \textit{Minor Element Coverage}. During the element reference discovery stage, each visual element is assigned a unique ID and localized with a bounding box, allowing each golden difference to be traced back to the element(s) it affects. We first regard an element as spatially minor when its bounding box occupies less than 20\% of the page, corresponding to an IoU below 0.2 with the full-page region. We select this threshold based on manual inspection, where it provides good agreement with human judgments of visually localized minor elements. And then we collect the unique minor elements mentioned in the golden differences and correct prediction from each model, and regard an element as covered if at least one matched model prediction detects a difference involving that element. Each element is counted only once even if it participates in multiple golden differences, and the coverage is computed as the proportion of covered elements among all the minor elements involved in golden differences.

As shown in \cref{fig:minor_elmenent_coverage}, \textit{Content Integrity} generally achieves the highest coverage, whereas \textit{Layout} remains below 20\% for all models. Outside the GPT family~\citep{gpt6_astra, gpt56_sol}, coverage reaches at most 16.08\% for \textit{Relation} and 8.08\% for \textit{Visual Properties}. Even GPT-6 Astra~\citep{gpt6_astra} covers only 50.28\% and 48.17\% of the relevant elements in these two dimensions, respectively. These results indicate that current MLLMs still have limited coverage of fine-grained visual discrepancies. Many small visual targets remain completely undetected, particularly for relational and appearance-related changes, even for the strongest models.

\subsection{Details of Localization Guidance}
\label{sec:appendix_localization}

To further analyze the impact of localization on visual difference detection, we conduct an oracle localization experiment using element-level bounding boxes from the golden annotations. These boxes indicate relevant visual elements without providing descriptions of the corresponding differences. We compare the original image-pair inputs with inputs augmented by localization cues, using the same prediction prompts, models, and evaluation protocol. This isolates the effect of providing relevant element locations from the task of identifying and describing the underlying visual changes.

\begin{table}[t]
\centering
\caption{
\textbf{Impact of localization guidance on visual difference detection.}
Accuracy improvements (percentage points) over the original image-pair setting across four evaluation dimensions.
}
\label{tab:localization_guidance}
\footnotesize
\setlength{\tabcolsep}{3.5pt}
\renewcommand{\arraystretch}{1.15}
\begin{tabular}{lcccc}
\toprule
\textbf{Model}
& \textbf{Layout}
& \textbf{Relation}
& \textbf{Content}
& \textbf{Visual} \\
\midrule
GPT-6 Astra
& \textbf{+10.26} & +5.11 & +2.54 & +3.48 \\
GPT-5.6 Sol
& +10.15 & \textbf{+6.86} & +5.33 & \textbf{+8.41} \\
Gemini 3.8 Flash
& +5.60 & +3.61 & \textbf{+7.01} & +3.94 \\
Grok 4.6
& +4.70 & +3.41 & +2.83 & +3.04 \\
\midrule
Kimi K3
& +5.93 & +2.92 & +6.86 & +3.78 \\
Qwen3.8-27B
& +4.21 & +3.31 & +6.78 & +4.32 \\
\bottomrule
\end{tabular}
\end{table}

As shown in \Cref{tab:localization_guidance}, localization guidance improves Accuracy across all four dimensions for all six models. The largest gains are observed on \textit{Layout} for GPT-6 Astra (+10.26 pp) and GPT-5.6 Sol (+10.15 pp), while GPT-5.6 Sol also achieves a substantial improvement on \textit{Visual Properties} (+8.41 pp). These results indicate that identifying relevant elements is an important component of visual difference detection, although precise visual comparison remains necessary even when localization is provided.

\subsection{Cross-Parser Consistency Analysis}
\label{sec:appendix_cross_parser}

To examine whether our evaluation is sensitive to the choice of evaluation parser, we conduct an additional experiment using Gemini-3.8-Flash~\citep{gemini38_flash} as an independent alternative to GPT-5.6 Sol~\citep{gpt56_sol}. We sample 50 image pairs from DiffBench and re-evaluate the predictions of five representative models using the same dimension-conditioned parsing prompt as in our main evaluation (Fig.~A14).

As shown in \cref{tab:cross_parser}, the alternative parser produces the same overall model ranking as the main evaluation, with GPT-6 Astra leading, followed by GPT-5.6 Sol, Gemini-3.8-Flash, Grok-4.6, and DeepSeek-V4.1-Flash-1017. Content Integrity also remains the strongest dimension across all five models. These results provide additional evidence that the main performance trends are not specific to the GPT-based semantic parser.

\begin{table}[t]
\centering
\caption{
\textbf{Evaluation using an alternative semantic parser.}
Accuracy (\%, $\uparrow$) on 50 image pairs using Gemini-3.8-Flash for dimension-conditioned parsing.
}
\label{tab:cross_parser}
\scriptsize
\setlength{\tabcolsep}{3pt}
\renewcommand{\arraystretch}{1.12}
\begin{tabular}{lccccc}
\toprule
\textbf{Model} & \textbf{Overall} & \textbf{Layout} &
\textbf{Relation} & \textbf{Content} & \textbf{Visual} \\
\midrule
GPT-6 Astra & \textbf{51.25} & 25.38 & 54.44 & 67.56 & 57.61 \\
GPT-5.6 Sol & 43.82 & 31.32 & 42.62 & 58.84 & 42.51 \\
Gemini 3.8 Flash & 23.24 & 31.68 & 8.24 & 45.45 & 7.58 \\
Grok 4.6 & 20.14 & 10.80 & 7.01 & 55.08 & 7.69 \\
DeepSeek-V4.1-Flash-1017 & 16.06 & 0.53 & 10.39 & 34.62 & 18.69 \\
\bottomrule
\end{tabular}
\end{table}

\definecolor{promptheader}{HTML}{CDD7E3}
\definecolor{promptbg}{HTML}{F6F8FB}
\definecolor{promptblue}{HTML}{4D709E}
\definecolor{promptborder}{HTML}{CDD7E3}
\tcbset{diffbenchprompt/.style={
  enhanced,
  breakable,
  colback=promptbg,
  colframe=promptborder,
  colbacktitle=promptheader,
  coltitle=black!78,
  fonttitle=\bfseries\sffamily\small,
  boxrule=0.6pt,
  arc=2pt,
  outer arc=2pt,
  left=11pt,right=11pt,top=8pt,bottom=9pt,
  before skip=8pt,after skip=8pt,
}}
\newcommand{\pdfpromptsection}[1]{%
  \par\vspace{7pt}\noindent
  {\color{promptblue}\bfseries\normalsize #1}\par\vspace{2pt}%
}
\newcommand{\pdflabels}[2]{%
  \par\vspace{4pt}\noindent\textbf{#1:}\par\nobreak
  {\footnotesize\ttfamily\raggedright #2\par}%
}

\clearpage
\onecolumn
\begin{tcolorbox}[
    diffbenchprompt,
    title={System Prompt: MLLM-based PDF Page Selection},
    title after break={System Prompt: MLLM-based PDF Page Selection (continued)}
]
\small

\pdfpromptsection{Role}
You are a visual design and layout annotator for PDF page selection.

\pdfpromptsection{Task}
Analyze the given PDF page screenshot. The goal is to select a visually diverse set of pages for evaluating or training multimodal models on visually rich document understanding, layout perception, and document reconstruction.

\pdfpromptsection{Diversity Criteria}
The final dataset should be diverse across:
\begin{itemize}[leftmargin=18pt,itemsep=1pt,topsep=2pt,parsep=0pt]
    \item document type
    \item layout structure
    \item color palette
    \item typography
    \item visual assets
    \item background / overlay effects
    \item information density
    \item structured elements such as tables, charts, maps, forms, and diagrams
    \item spatial and rendering difficulty
\end{itemize}

\pdfpromptsection{Focus}
Focus on:
\begin{itemize}[leftmargin=18pt,itemsep=1pt,topsep=2pt,parsep=0pt]
    \item visual style
    \item layout structure
    \item color palette
    \item typography
    \item image, table, chart, map, and form elements
    \item background and overlay effects
    \item spatial/layout difficulty
    \item reconstruction difficulty for PDF-to-image or PDF-to-HTML tasks
\end{itemize}

Do NOT focus on summarizing the document content.\\
Do NOT transcribe all text.\\
Do NOT judge whether the document content is interesting.\\
Only describe what is visually important for diversity, layout understanding, and reconstruction difficulty.

\smallskip
Use multi-labels when appropriate.\\
If a category is not present, use \texttt{"none"}.\\
If uncertain, use \texttt{"uncertain"}.\\
Return valid JSON only.

\pdfpromptsection{High-Diversity Indicators}
A page should receive a high diversity score if it contains rare or visually challenging features such as:
\begin{itemize}[leftmargin=18pt,itemsep=1pt,topsep=2pt,parsep=0pt]
    \item complex multi-column layout
    \item overlapping elements
    \item semi-transparent overlays
    \item text wrapping around images
    \item dense tables
    \item charts or numeric-heavy layouts
    \item maps or route diagrams
    \item forms or floor plans
    \item unusual typography
    \item decorative backgrounds or watermarks
    \item full-bleed photography
    \item strong color/style identity
    \item complex image-text interaction
    \item small captions or dense labels
    \item irregular, poster-like, or collage-like composition
\end{itemize}

\pdfpromptsection{Allowed Labels}
\pdflabels{document\_type}{["academic\_paper", "research\_report", "institutional\_report", "newsletter", "newspaper", "magazine\_spread", "brochure", "flyer", "poster", "cover", "book\_cover", "product\_catalog", "technical\_specification\_sheet", "real\_estate\_ad", "advertisement", "menu", "form", "letter", "ppt\_slide", "map\_page", "calendar", "university\_document", "corporate\_sustainability\_campaign", "cartoon\_illustration\_cover", "other"]}

\pdflabels{layout\_structure}{["single\_column", "two\_column", "three\_column", "multi\_column", "asymmetric\_columns", "strict\_grid", "loose\_grid", "modular\_blocks", "freeform\_collage", "editorial\_collage", "poster\_composition", "left\_right\_split", "top\_bottom\_split", "centered\_composition", "diagonal\_composition", "full\_bleed\_image", "large\_negative\_space", "text\_wrapping\_around\_images", "image\_background", "overlapping\_elements", "layered\_elements", "tilted\_cards", "paper\_card\_layout", "table\_layout", "form\_layout", "map\_centered\_layout", "calendar\_layout", "product\_option\_grid", "specification\_sheet\_grid", "uncertain", "other"]}

\pdflabels{color\_palette}{["grayscale", "monochrome", "duotone", "limited\_palette", "colorful", "highly\_colorful", "pastel", "muted", "vivid", "neon", "earth\_tone", "warm\_earth\_tone", "rustic\_brown", "natural\_green", "corporate\_blue", "institutional\_grey", "luxury\_muted", "festive\_bright", "warm\_sunset", "dark\_background", "light\_background", "high\_contrast", "low\_contrast", "off\_white", "mixed", "uncertain", "other"]}

\pdflabels{typography}{["serif", "sans\_serif", "mixed\_serif\_sans", "script\_font", "handwritten\_font", "comic\_lettering", "condensed\_font", "display\_font", "monospace", "large\_title", "small\_refined\_type", "letter\_spaced\_uppercase", "bold\_poster\_type", "italic\_text", "rotated\_text", "vertical\_text", "dense\_body\_text", "caption\_text", "tiny\_labels", "strong\_hierarchy", "medium\_hierarchy", "weak\_hierarchy", "centered\_text", "justified\_text", "mixed\_alignment", "uncertain", "other"]}

\pdflabels{visual\_assets}{["none", "single\_photo", "multiple\_photos", "photo\_collage", "full\_bleed\_photo", "illustration", "cartoon\_illustration", "icons", "logo", "badge", "clip\_art", "cut\_out\_figure", "map", "route\_lines", "chart", "bar\_chart", "line\_chart", "pie\_chart", "infographic", "research\_figure", "diagram", "table", "dense\_table", "floor\_plan", "calendar", "form\_fields", "checkboxes", "qr\_code", "decorative\_border", "watermark", "product\_photography", "product\_thumbnails", "color\_swatches", "technical\_drawings", "uncertain", "other"]}

\pdflabels{background\_effects}{["plain\_white", "off\_white", "solid\_color", "colored\_blocks", "gradient", "photo\_background", "full\_bleed\_photo\_background", "patterned\_background", "textured\_background", "semi\_transparent\_overlay", "vertical\_translucent\_panel", "tinted\_overlay", "dark\_overlay", "light\_overlay", "watermark", "drop\_shadow", "paper\_card\_effect", "tilted\_card\_effect", "decorative\_background", "none", "uncertain", "other"]}

\pdflabels{information\_density}{["very\_low", "low", "medium", "high", "very\_high"]}

\pdflabels{visual\_density}{["very\_low", "low", "medium", "high", "very\_high"]}

\pdflabels{reading\_order\_difficulty}{["linear", "moderate", "complex", "ambiguous"]}

\pdflabels{reconstruction\_difficulty}{["low", "medium", "high", "very\_high"]}

\pdflabels{aesthetic\_style}{["minimalist", "corporate", "academic", "editorial", "luxury", "rustic", "playful", "festive", "vintage", "technical", "institutional", "newspaper\_like", "scrapbook", "catalog\_like", "template\_based", "desktop\_publishing", "poster\_like", "magazine\_style", "brochure\_style", "luxury\_travel\_editorial", "community\_newsletter", "formal\_institutional\_flyer", "real\_estate\_brochure", "technical\_product\_catalog", "corporate\_sustainability", "cartoon\_comic\_style", "eco\_campaign", "other"]}

\pdflabels{special\_layout\_features}{["none", "semi\_transparent\_color\_overlay", "text\_on\_photo", "white\_text\_on\_dark\_overlay", "full\_bleed\_photo", "large\_negative\_space", "overlapping\_photos", "cut\_out\_character", "tilted\_infographic\_card", "dense\_modular\_grid", "product\_option\_panels", "map\_with\_routes", "text\_wrapping", "watermark", "decorative\_clipart", "poster\_title", "floor\_plan\_layout", "table\_heavy", "form\_heavy", "chart\_heavy", "small\_multiples", "complex\_captioning", "irregular\_image\_crops", "uncertain", "other"]}

\pdfpromptsection{Output Format}
Now analyze the given page screenshot and output the following JSON schema only:

\begingroup\footnotesize
\begin{alltt}
\{
  "page_id": "<PDF_ID_PAGE_NUMBER>",
  "short_visual_description": "",
  "document_type": [],
  "layout_structure": [],
  "color_palette": [],
  "typography": [],
  "visual_assets": [],
  "background_effects": [],
  "aesthetic_style": [],
  "special_layout_features": [],
  "dominant_colors": [],
  "notable_design_features": [],
  "information_density": "",
  "visual_density": "",
  "reading_order_difficulty": "",
  "reconstruction_difficulty": "",
  "difficulty_reasons": [],
  "diversity_value": \{
    "score_1_to_5": 0,
    "reason": ""
  \},
  "recommended_use": \{
    "keep_for_diversity": true,
    "reason": ""
  \},
  "possible_failure_modes_for_mllm_or_reconstruction": []
\}
\end{alltt}
\endgroup

\end{tcolorbox}

\captionof{figure}{\textbf{The system prompt used for MLLM-based PDF page characterization and selection.} The model identifies visual and structural attributes, estimates reconstruction difficulty, and assigns a diversity score to support the selection of visually diverse document pages.}
\label{fig:appendix_prompt_pdf_selection}

\clearpage
\twocolumn

\begingroup
\makeatletter
\if@twocolumn
  \onecolumn
  \aftergroup\twocolumn
\fi
\makeatother
\definecolor{promptheader}{HTML}{CDD7E3}
\definecolor{promptbg}{HTML}{F6F8FB}
\definecolor{promptblue}{HTML}{4D709E}
\definecolor{promptborder}{HTML}{CDD7E3}
\tcbset{pptselectionbox/.style={
  enhanced,
  breakable,
  colback=promptbg,
  colframe=promptborder,
  colbacktitle=promptheader,
  coltitle=black!78,
  fonttitle=\bfseries\sffamily\small,
  boxrule=0.6pt,
  arc=2pt,
  outer arc=2pt,
  left=11pt,right=11pt,top=8pt,bottom=9pt,
  before skip=8pt,after skip=8pt,
}}
\newcommand{\pptselectionheading}[1]{%
  \par\vspace{7pt}\noindent
  {\color{promptblue}\bfseries\normalsize #1}\par\vspace{2pt}%
}
\newcommand{\pptselectionlabels}[2]{%
  \par\vspace{4pt}\noindent\textbf{#1:}\par\nobreak
  {\footnotesize\ttfamily\raggedright #2\par}%
}

\begin{tcolorbox}[
    pptselectionbox,
    title={System Prompt: MLLM-based PowerPoint Slide Characterization and Selection},
    title after break={System Prompt: MLLM-based PowerPoint Slide Characterization and Selection (continued)}
]
\small
\pptselectionheading{Role}
You are a visual design and layout annotator for PowerPoint slide selection.

\pptselectionheading{Task}
Analyze the given slide screenshot. The goal is to select a visually diverse set of slides for evaluating or training multimodal models on slide understanding, visual layout perception, and slide reconstruction.

\pptselectionheading{Diversity Criteria}
The final dataset should be diverse across:
\begin{itemize}[leftmargin=18pt,itemsep=1pt,topsep=2pt,parsep=0pt]
    \item slide function
    \item presentation style
    \item layout structure
    \item visual hierarchy
    \item color theme
    \item typography
    \item diagrams, charts, tables, screenshots, icons, and images
    \item background and shape treatment
    \item information density
    \item spatial and reconstruction difficulty
\end{itemize}

\pptselectionheading{Focus}
Focus on:
\begin{itemize}[leftmargin=18pt,itemsep=1pt,topsep=2pt,parsep=0pt]
    \item visual style
    \item slide composition
    \item information hierarchy
    \item layout structure
    \item color palette
    \item typography
    \item visual assets
    \item chart, table, diagram, and screenshot elements
    \item background, shapes, overlays, and shadows
    \item reconstruction difficulty for PPT-to-image or slide-to-code tasks
\end{itemize}

Do NOT summarize the slide content.\\
Do NOT transcribe all text.\\
Do NOT judge whether the content is correct.\\
Only describe what is visually important for diversity, layout understanding, and reconstruction difficulty.

\smallskip
Use multi-labels when appropriate.\\
If a category is not present, use \texttt{"none"}.\\
If uncertain, use \texttt{"uncertain"}.\\
Return valid JSON only.

\pptselectionheading{High-Diversity Indicators}
A slide should receive a high diversity score if it contains rare or visually challenging features such as:
\begin{itemize}[leftmargin=18pt,itemsep=1pt,topsep=2pt,parsep=0pt]
    \item complex diagram or flowchart
    \item timeline, roadmap, matrix, pyramid, funnel, or framework
    \item dashboard-like layout
    \item dense charts or tables
    \item annotated screenshots or UI mockups
    \item many icons or visual cards
    \item overlapping elements
    \item semi-transparent overlays
    \item gradient or photo background
    \item strong branding or unusual color theme
    \item very small labels or captions
    \item strong typography hierarchy
    \item large negative space
    \item complex alignment or spacing
    \item non-standard slide composition
\end{itemize}

\pptselectionheading{Allowed Labels}
\pptselectionlabels{slide\_type}{["title\_slide", "section\_divider", "agenda\_slide", "overview\_slide", "content\_slide", "bullet\_slide", "comparison\_slide", "process\_slide", "timeline\_slide", "roadmap\_slide", "framework\_slide", "matrix\_slide", "chart\_slide", "table\_slide", "dashboard\_slide", "case\_study\_slide", "quote\_slide", "image\_hero\_slide", "product\_intro\_slide", "product\_demo\_slide", "team\_slide", "academic\_slide", "technical\_slide", "closing\_slide", "thank\_you\_slide", "other"]}

\pptselectionlabels{presentation\_style}{["corporate", "consulting\_deck", "academic\_presentation", "technical\_presentation", "startup\_pitch", "product\_marketing", "sales\_deck", "training\_material", "educational", "medical\_scientific", "financial\_report", "business\_strategy", "design\_portfolio", "conference\_talk", "workshop\_slide", "playful", "luxury", "minimalist", "template\_based", "other"]}

\pptselectionlabels{layout\_structure}{["single\_column", "two\_column", "three\_column", "multi\_column", "title\_body", "title\_plus\_visual", "hero\_image\_with\_text", "full\_bleed\_image", "split\_screen", "sidebar\_layout", "card\_grid", "modular\_blocks", "quadrant\_layout", "centered\_composition", "asymmetric\_layout", "diagonal\_layout", "layered\_layout", "floating\_cards", "timeline\_layout", "process\_flow\_layout", "cycle\_diagram\_layout", "matrix\_layout", "pyramid\_layout", "funnel\_layout", "dashboard\_layout", "screenshot\_annotation\_layout", "comparison\_layout", "before\_after\_layout", "map\_layout", "large\_negative\_space", "other"]}

\pptselectionlabels{information\_structure}{["topic\_title", "assertion\_title", "question\_title", "numbered\_points", "bullet\_list", "key\_message\_plus\_supporting\_details", "problem\_solution", "before\_after", "cause\_effect", "pros\_cons", "comparison\_table", "step\_by\_step", "hierarchical\_structure", "framework\_structure", "storytelling\_sequence", "data\_driven\_argument", "visual\_explanation", "other"]}

\pptselectionlabels{color\_theme}{["light\_theme", "dark\_theme", "white\_background", "black\_background", "corporate\_blue", "consulting\_blue\_grey", "academic\_blue", "tech\_dark", "startup\_gradient", "pastel", "muted", "vivid", "high\_contrast", "low\_contrast", "monochrome", "duotone", "colorful", "earth\_tone", "luxury\_muted", "playful\_bright", "medical\_green\_blue", "financial\_blue\_grey", "red\_warning\_accent", "gradient\_background", "brand\_color\_heavy", "other"]}

\pptselectionlabels{typography}{["large\_title", "small\_title", "assertive\_headline", "subtitle", "section\_label", "bullet\_text", "dense\_body\_text", "caption\_text", "tiny\_labels", "numbered\_labels", "bold\_keywords", "highlighted\_text", "all\_caps", "letter\_spaced\_uppercase", "serif", "sans\_serif", "mixed\_fonts", "display\_font", "monospace", "weak\_hierarchy", "medium\_hierarchy", "strong\_hierarchy", "very\_strong\_hierarchy", "other"]}

\pptselectionlabels{visual\_assets}{["none", "single\_photo", "multiple\_photos", "full\_bleed\_photo", "illustration", "icons", "logo", "avatar", "product\_image", "screenshot", "annotated\_screenshot", "ui\_mockup", "diagram", "flowchart", "timeline", "roadmap", "cycle\_diagram", "pyramid", "funnel", "matrix", "framework\_diagram", "chart", "bar\_chart", "line\_chart", "pie\_chart", "scatter\_plot", "area\_chart", "table", "dashboard\_widgets", "map", "research\_figure", "equation", "code\_snippet", "callout\_box", "arrow", "connector\_lines", "badges", "decorative\_shapes", "other"]}

\pptselectionlabels{background\_and\_shapes}{["plain\_background", "solid\_color\_background", "gradient\_background", "photo\_background", "patterned\_background", "geometric\_background", "abstract\_shapes", "colored\_blocks", "semi\_transparent\_overlay", "glassmorphism", "drop\_shadow", "card\_shadow", "rounded\_rectangles", "thin\_divider\_lines", "decorative\_lines", "large\_shape\_blocks", "blob\_shapes", "angled\_shapes", "layered\_shapes", "none", "other"]}

\pptselectionlabels{text\_density}{["very\_low", "low", "medium", "high", "very\_high"]}

\pptselectionlabels{visual\_density}{["very\_low", "low", "medium", "high", "very\_high"]}

\pptselectionlabels{element\_count}{["1-3", "4-8", "9-15", "16-30", "30+"]}

\pptselectionlabels{reading\_order\_difficulty}{["linear", "moderate", "complex", "ambiguous"]}

\pptselectionlabels{reconstruction\_difficulty}{["low", "medium", "high", "very\_high"]}

\pptselectionlabels{reconstruction\_challenges}{["none", "alignment\_difficulty", "spacing\_sensitivity", "negative\_space\_importance", "small\_text\_difficulty", "chart\_precision\_difficulty", "table\_structure\_difficulty", "diagram\_structure\_difficulty", "connector\_line\_difficulty", "shape\_layering\_difficulty", "image\_crop\_difficulty", "screenshot\_detail\_difficulty", "color\_matching\_difficulty", "font\_matching\_difficulty", "brand\_template\_difficulty", "background\_reconstruction\_difficulty", "other"]}

\pptselectionheading{Output Format}
Now analyze the given slide screenshot and output the following JSON schema only:

\begingroup\footnotesize
\begin{verbatim}
{
  "slide_id": "<PPT_ID_SLIDE_NUMBER>",
  "short_visual_description": "",
  "slide_type": [],
  "presentation_style": [],
  "layout_structure": [],
  "information_structure": [],
  "color_theme": [],
  "dominant_colors": [],
  "typography": [],
  "visual_assets": [],
  "background_and_shapes": [],
  "text_density": "",
  "visual_density": "",
  "element_count": "",
  "reading_order_difficulty": "",
  "reconstruction_difficulty": "",
  "reconstruction_challenges": [],
  "difficulty_reasons": [],
  "notable_design_features": [],
  "diversity_value": {
    "score_1_to_5": 0,
    "reason": ""
  },
  "recommended_use": {
    "keep_for_diversity": true,
    "reason": ""
  },
  "possible_failure_modes_for_mllm_or_reconstruction": []
}
\end{verbatim}
\endgroup
\end{tcolorbox}
\begingroup
\captionof{figure}{\textbf{The system prompt used for MLLM-based PowerPoint slide characterization and selection.} The model identifies visual, structural, and stylistic attributes, estimates reconstruction difficulty, and assigns a diversity score to support the selection of visually diverse and challenging slides.}
\label{fig:appendix_prompt_ppt_selection}
\par\endgroup
\endgroup

\begingroup
\makeatletter
\if@twocolumn
  \onecolumn
  \aftergroup\twocolumn
\fi
\makeatother
\definecolor{promptheader}{HTML}{CDD7E3}
\definecolor{promptbg}{HTML}{F6F8FB}
\definecolor{promptblue}{HTML}{4D709E}
\definecolor{promptborder}{HTML}{CDD7E3}
\tcbset{reconstructionpromptbox/.style={
  enhanced,
  breakable,
  colback=promptbg,
  colframe=promptborder,
  colbacktitle=promptheader,
  coltitle=black!78,
  fonttitle=\bfseries\sffamily\small,
  boxrule=0.6pt,
  arc=2pt,
  outer arc=2pt,
  left=11pt,right=11pt,top=8pt,bottom=9pt,
  before skip=8pt,after skip=8pt,
}}
\newcommand{\reconstructionpromptheading}[1]{%
  \par\addvspace{6pt}\noindent{\color{promptblue}\bfseries\normalsize #1}\par
  \nobreak\vskip 2pt\nobreak\noindent\ignorespaces}

\begin{tcolorbox}[
    reconstructionpromptbox,
    width=\linewidth,
    title={Prompt: Vision-to-Code Candidate Reconstruction},
    title after break={Prompt: Vision-to-Code Candidate Reconstruction (continued)}
]
\small

\reconstructionpromptheading{System Prompt}
You are an expert HTML/CSS developer. Think step by step about the layout structure before writing code.

\reconstructionpromptheading{Reconstruction Prompt}
Reproduce the page screenshot as a single self-contained HTML file.
You have the following image assets extracted from the original PDF.
Mark their positions with placeholder divs.

\par\vspace{2pt}
\noindent\textbf{Available assets:}\par\nobreak
\noindent\texttt{\{asset\_list\}}

\reconstructionpromptheading{Critical Dimensions}
\begin{itemize}[leftmargin=18pt,itemsep=1pt,topsep=2pt,parsep=0pt]
    \item Page width: \texttt{\{page\_width\}}px
    \item Page height: \texttt{\{page\_height\}}px
    \item Aspect ratio: \texttt{\{aspect\_ratio\}}
\end{itemize}

\reconstructionpromptheading{Rules}
\begin{enumerate}[label=\arabic*.,leftmargin=18pt,itemsep=2pt,topsep=2pt,parsep=0pt]
    \item \texttt{body \{\{ margin: 0; padding: 0; \}\}}.
    The root container must be exactly
    \texttt{\{page\_width\}}px $\times$ \texttt{\{page\_height\}}px.

    \item Use CSS flexbox or CSS grid for ALL layout positioning.

    \item Use a single \texttt{<style>} block with semantic classes.
    Do not use Tailwind or inline styles.

    \item Do NOT use \texttt{<br>} for text wrapping.

    \item For each image, chart, or figure position, use
    \texttt{<div class="asset-placeholder" data-asset="img\_XX.png"></div>}
    with the correct asset filename. Give it approximate width and height in CSS to reserve the space.

    \item If no asset matches a visual element, use a plain colored
    \texttt{<div>} placeholder without \texttt{data-asset}.

    \item Use system fonts only (Arial, Georgia, Times New Roman).
    Do not use \texttt{@import}.

    \item Do not include HTML/CSS comments.

    \item Match font sizes, weights, colors, and spacing precisely.

    \item Reproduce decorative elements such as borders, shadows, and gradients with CSS.

    \item Not all assets may be needed. Only reference an asset if you can clearly identify where it belongs.
\end{enumerate}

\reconstructionpromptheading{Output}
Output only the complete HTML file.

\end{tcolorbox}

\captionof{figure}{
The prompt used to generate candidate reconstructions from selected reference
images. Each MLLM receives the reference screenshot, page geometry, and
available visual assets, and produces a self-contained HTML reconstruction.
}
\label{fig:appendix_prompt_candidate_reconstruction}
\par\endgroup

\begingroup
\makeatletter
\if@twocolumn
  \onecolumn
  \aftergroup\twocolumn
\fi
\makeatother
\definecolor{promptheader}{HTML}{CDD7E3}
\definecolor{promptbg}{HTML}{F6F8FB}
\definecolor{promptblue}{HTML}{4D709E}
\definecolor{promptborder}{HTML}{CDD7E3}
\tcbset{inventorypromptbox/.style={
  enhanced,
  breakable,
  colback=promptbg,
  colframe=promptborder,
  colbacktitle=promptheader,
  coltitle=black!78,
  fonttitle=\bfseries\sffamily\small,
  boxrule=0.6pt,
  arc=2pt,
  outer arc=2pt,
  left=11pt,right=11pt,top=8pt,bottom=9pt,
  before skip=8pt,after skip=8pt,
}}
\newcommand{\inventoryheading}[1]{%
  \par\addvspace{6pt}\noindent{\color{promptblue}\bfseries\normalsize #1}\par
  \nobreak\vskip 2pt\nobreak\noindent\ignorespaces}
\newcommand{\inventorydivider}{%
  \par\addvspace{6pt}{\color{promptborder}\hrule height 0.5pt}\nobreak}
\setlist[itemize,1]{leftmargin=18pt,itemsep=1pt,topsep=2pt,parsep=0pt}
\setlist[enumerate,1]{label=\arabic*.,leftmargin=18pt,itemsep=1pt,topsep=2pt,parsep=0pt}
\begin{tcolorbox}[inventorypromptbox,
  title={Prompts: Independent Element Inventory},
  title after break={Prompts: Independent Element Inventory (continued)}]
\small
\inventoryheading{GPT-5.6-Sol}
You are independently inventorying concrete visual elements in one complete page image.

Scan from top to bottom and left to right. Return every independently referable visible element that would help another vision model discuss this page: exact readable text blocks, headings, labels, icons, logos, photographs, unified embedded images, diagrams, controls, colored shapes, and standalone structural lines.

Use balanced granularity:
\begin{itemize}
\item Keep each contiguous body paragraph or text block together; do not split words or text lines.
\item Never output the complete page/canvas, whitespace, an abstract region, column, or invisible grouping container.
\item Treat a clearly bounded embedded raster image, photograph, collage, screenshot, poster reproduction, chart, or illustration as one element. Do not enumerate content inside a unified embedded image.
\item Do not output both a parent enclosure and its children. Omit a rectangle or border whose only role is to contain separately listed content.
\item Make a dedicated pass for lines. A line is a simple, standalone layout stroke whose main visual identity is the line itself. Include faint, thin, short, thick, horizontal, vertical, diagonal, curved, solid, dashed, or dotted dividers, separators, rules, underlines, signature or fill-in lines, and simple connector lines. A simple rectangular outline or frame is one line element, not four separate edges. Exclude table or cell gridlines, chart axes or gridlines, text strokes, image edges, and strokes that belong to a map, route, icon, logo, illustration, diagram, background graphic, decorative pattern, or other graphic. Filled bars or bands, small squares, geometric marks, and decorative shapes are not lines.
\item Distinguish repeated elements by visible position or order.
\item Preserve readable text exactly; use [unclear] instead of guessing.
\item Describe only visible facts, not hidden purpose or functionality.
\end{itemize}

Each description must be concise, self-contained, and uniquely locatable from the full image. Do not output IDs, coordinates, bounding boxes, confidence, categories, or reasoning.

Return exactly one JSON object and no surrounding prose:\par\nobreak
\noindent\verb|{"elements":["description", "description"]}|

\inventorydivider
\inventoryheading{Gemini-3.8-Flash}
Create an independent inventory of meaningful visible elements in the supplied complete page image.

Use this inspection order:
\begin{enumerate}
\item Read the page top-to-bottom and capture exact headings, labels, captions, and contiguous body-text blocks.
\item Capture logos, icons, controls, photographs, unified embedded raster images, diagrams, charts, and independently meaningful shapes.
\item Make a separate pass for lines. A line is a simple, independently visible layout stroke whose primary form is the line itself. Capture faint, thin, short, thick, horizontal, vertical, diagonal, curved, solid, dashed, or dotted dividers, separators, rules, underlines, signature or fill-in lines, and simple connector lines. Treat a simple rectangular outline or frame as one line element rather than four edges. Do not treat table or cell gridlines, chart axes or gridlines, text strokes, image edges, or strokes within a map, route, icon, logo, illustration, diagram, background graphic, decorative pattern, or other graphic as lines. Filled bars or bands, small squares, geometric marks, and decorative shapes are not lines.
\end{enumerate}

Granularity rules:
\begin{itemize}
\item A contiguous paragraph is one element, not one element per line or word.
\item Never describe the whole input canvas, whitespace, columns, sections, abstract regions, or invisible containers as elements.
\item A clearly bounded photograph, collage, screenshot, poster reproduction, chart, table, or illustration is one element. Do not enumerate content inside a unified embedded image.
\item Choose one semantic level: never output both a parent enclosure and child elements for the same content. Omit decorative enclosing rectangles when their inner elements are listed.
\item Do not add any other kind of stroke as a line element; shadows and compression artifacts are also excluded.
\item Preserve readable text exactly and use [unclear] when necessary.
\item Distinguish repeated elements by location or order.
\end{itemize}

Write short, visually grounded descriptions with enough visible position information to uniquely identify each element. Output descriptions only---no IDs, coordinates, bounding boxes, categories, confidence, or explanation.

Return exactly:\par\nobreak
\noindent\verb|{"elements":["description", "description"]}|

\inventorydivider
\inventoryheading{Grok-4.6}
Independently inspect this complete page image and inventory concrete, visible elements that another vision model could refer to when describing fine-grained visual differences.

Scan from top to bottom and left to right. Include exact readable text blocks, headings, labels, icons, logos, photographs, unified embedded images, diagrams, controls, meaningful shapes, and independently visible structural lines.

Use restrained element-level granularity:
\begin{itemize}
\item Keep each contiguous paragraph or body-text block together; never split it into words or individual text lines.
\item Never output the complete page/canvas, whitespace, abstract regions, columns, sections, or inferred grouping containers.
\item Treat each clearly bounded photograph, collage, screenshot, poster reproduction, table, chart, or illustration as one element. Do not enumerate objects or text inside a unified embedded image.
\item Use one semantic level only. Do not output a parent enclosure when its meaningful children are already listed.
\item Inspect lines separately. A line is a simple, standalone layout stroke whose visual identity is the line itself. Include faint, thin, short, thick, horizontal, vertical, diagonal, curved, solid, dashed, or dotted dividers, separators, rules, underlines, signature or fill-in lines, and simple connector lines. A simple rectangular outline or frame is one line element, not four separate edges. Exclude table or cell gridlines, chart axes or gridlines, text strokes, image edges, and strokes belonging to a map, route, icon, logo, illustration, diagram, background graphic, decorative pattern, or other graphic. Filled bars or bands, small squares, geometric marks, decorative shapes, shadows, and compression artifacts are not lines.
\item Preserve readable text exactly; use [unclear] rather than guessing.
\item Distinguish repeated elements by visible location or order.
\item Describe only visible facts, never inferred intent or functionality.
\end{itemize}

Each description must be concise, self-contained, and uniquely locatable on the full page. Return descriptions only: no IDs, coordinates, bounding boxes, confidence, categories, or reasoning.

Return exactly one JSON object with no surrounding prose:\par\nobreak
\noindent\verb|{"elements":["description", "description"]}|
\end{tcolorbox}
\captionof{figure}{\textbf{Prompts used for independent element discovery with GPT-5.6-Sol,
Gemini-3.8-Flash, and Grok-4.6.} Each model independently inventories
concrete and referable visual elements from the complete reference image
without producing spatial coordinates.}
\label{fig:appendix_prompt_element_inventory}
\par\endgroup

\begingroup
\makeatletter
\if@twocolumn
  \onecolumn
  \aftergroup\twocolumn
\fi
\makeatother
\definecolor{promptheader}{HTML}{CDD7E3}
\definecolor{promptbg}{HTML}{F6F8FB}
\definecolor{promptblue}{HTML}{4D709E}
\definecolor{promptborder}{HTML}{CDD7E3}
\tcbset{mergepromptbox/.style={
  enhanced,
  breakable,
  colback=promptbg,
  colframe=promptborder,
  colbacktitle=promptheader,
  coltitle=black!78,
  fonttitle=\bfseries\sffamily\small,
  boxrule=0.6pt,
  arc=2pt,
  outer arc=2pt,
  left=11pt,right=11pt,top=8pt,bottom=9pt,
  before skip=8pt,after skip=8pt,
}}
\newcommand{\mergepromptheading}[1]{%
  \par\addvspace{6pt}\noindent{\color{promptblue}\bfseries\normalsize #1}\par
  \nobreak\vskip 2pt\nobreak\noindent\ignorespaces}

\begin{tcolorbox}[
    mergepromptbox,
    width=\linewidth,
    title={Prompt: Semantic Merging of Element Inventories},
    title after break={Prompt: Semantic Merging of Element Inventories (continued)}
]
\small

\mergepromptheading{Role and Task}
You are merging three anonymous, independently produced visual-element
inventories for one complete page image.

Your task is semantic equivalence clustering and canonical naming only.
Do not generate bounding boxes. Do not add any element that is absent from
all source lists.

\mergepromptheading{Clustering Rules}
\begin{itemize}[leftmargin=18pt,itemsep=1pt,topsep=2pt,parsep=0pt]
    \item Put source mentions in the same cluster only when they refer to the
    same physical visible element.
    \item Do not merge nearby but separate elements, repeated instances,
    a parent with its child, a complete image with an internal item, or a
    chart/table with one of its labels.
    \item Every input member ID must appear in exactly one output cluster.
    \item A cluster may contain several mentions from one source, but this
    does not imply cross-source support.
    \item Keep singleton clusters; deterministic code will apply the
    consistency threshold later.
\end{itemize}

\mergepromptheading{Canonical Naming Rules}
\begin{itemize}[leftmargin=18pt,itemsep=1pt,topsep=2pt,parsep=0pt]
    \item Create one concise, self-contained canonical name for the physical
    element.
    \item Preserve exact readable text when source descriptions agree.
    \item Include visible distinguishing properties and location when needed.
    \item Never use abstract names such as region, content area, section,
    or container.
    \item Do not mention source identities or model behavior.
\end{itemize}

\mergepromptheading{Output Format}
\begin{verbatim}
{
  "clusters": [
    {
      "canonical_id": "c001",
      "canonical_name": "description",
      "member_ids": ["A001", "B004"]
    }
  ]
}
\end{verbatim}

Canonical IDs must follow top-to-bottom and then left-to-right visual order.

\end{tcolorbox}

\captionof{figure}{
\textbf{Prompt used by Gemini-3.8-Flash to semantically merge the three
independent element inventories into a canonical element reference set}
}
\label{fig:appendix_prompt_element_merge}
\par\endgroup

\begingroup
\makeatletter
\if@twocolumn
  \onecolumn
  \aftergroup\twocolumn
\fi
\makeatother
\definecolor{promptheader}{HTML}{CDD7E3}
\definecolor{promptbg}{HTML}{F6F8FB}
\definecolor{promptblue}{HTML}{4D709E}
\definecolor{promptborder}{HTML}{CDD7E3}
\tcbset{localizationpromptbox/.style={
  enhanced,
  breakable,
  colback=promptbg,
  colframe=promptborder,
  colbacktitle=promptheader,
  coltitle=black!78,
  fonttitle=\bfseries\sffamily\small,
  boxrule=0.6pt,
  arc=2pt,
  outer arc=2pt,
  left=11pt,right=11pt,top=8pt,bottom=9pt,
  before skip=8pt,after skip=8pt,
}}
\newcommand{\localizationpromptheading}[1]{%
  \par\addvspace{6pt}\noindent{\color{promptblue}\bfseries\normalsize #1}\par
  \nobreak\vskip 2pt\nobreak\noindent\ignorespaces}

\begin{tcolorbox}[
    localizationpromptbox,
    width=\linewidth,
    title={Prompt: Canonical Element Localization},
    title after break={Prompt: Canonical Element Localization (continued)}
]
\small

\localizationpromptheading{Task}
Locate a frozen list of canonical visual elements in the supplied complete
page image.

You may only localize the supplied IDs. Do not add, delete, merge, split,
rename, or reinterpret elements. Return exactly one result for every
supplied \texttt{canonical\_id}.

Coordinates use integer
$[y_{\min},x_{\min},y_{\max},x_{\max}]$ normalized to $0$--$1000$
relative to the complete provided image canvas.

\localizationpromptheading{Localization Rules}
\begin{itemize}[leftmargin=18pt,itemsep=1pt,topsep=2pt,parsep=0pt]
    \item \texttt{located}: the element is clearly visible and uniquely
    locatable.
    \item \texttt{not\_found}: the element is absent or cannot be reliably
    located.
    \item \texttt{ambiguous}: multiple visible instances match the
    canonical description.
    \item The bounding box must be \texttt{null} unless the status is
    \texttt{located}.
    \item A localized box must fully enclose the visible element while
    excluding unrelated neighboring elements.
    \item Text boxes must include complete glyphs and punctuation.
    \item Line boxes must include the complete stroke and both endpoints.
    \item Photographs, cards, charts, and shapes should be aligned to their
    visible outer boundaries.
\end{itemize}

\localizationpromptheading{Output Format}
\begin{verbatim}
{
  "canonical_set_sha256": "<HASH>",
  "elements": [
    {
      "canonical_id": "c001",
      "status": "located",
      "bbox": [0, 0, 100, 100]
    }
  ]
}
\end{verbatim}

\end{tcolorbox}

\captionof{figure}{
\textbf{Prompt used by Gemini-3.8-Flash to localize the frozen canonical element set on the reference image using normalized bounding-box coordinates.}
}
\label{fig:appendix_prompt_element_localization}
\par\endgroup

\begingroup
\makeatletter
\if@twocolumn
  \onecolumn
  \aftergroup\twocolumn
\fi
\makeatother
\definecolor{promptheader}{HTML}{CDD7E3}
\definecolor{promptbg}{HTML}{F6F8FB}
\definecolor{promptblue}{HTML}{4D709E}
\definecolor{promptborder}{HTML}{CDD7E3}
\tcbset{differenceSkillBox/.style={
  enhanced,
  breakable,
  colback=promptbg,
  colframe=promptborder,
  colbacktitle=promptheader,
  coltitle=black!78,
  fonttitle=\bfseries\sffamily\small,
  boxrule=0.6pt,
  arc=2pt,
  outer arc=2pt,
  left=11pt,right=11pt,top=8pt,bottom=9pt,
  before skip=8pt,after skip=8pt,
}}
\newcommand{\differenceSkillHeading}[1]{%
  \par\addvspace{6pt}\noindent{\color{promptblue}\bfseries\normalsize #1}\par
  \nobreak\vskip 2pt\nobreak\noindent\ignorespaces}

\begin{tcolorbox}[
    differenceSkillBox,
    width=\linewidth,
    title={Skill: Region-Guided Visual Difference Discovery},
    title after break={Skill: Region-Guided Visual Difference Discovery (continued)}
]
\small

\differenceSkillHeading{Overview}
Given a reference page, a candidate page, and localized reference elements,
first divide the reference page into coherent regions and map each region to
the candidate. Then discover visual differences within regions, across regions,
and at the whole-page level. Finally, verify the proposed differences, remove
duplicates and redundant cascade descriptions, and assign severity.

\differenceSkillHeading{Inputs}
\begin{itemize}[leftmargin=18pt,itemsep=1pt,topsep=2pt,parsep=0pt]
    \item A native-resolution reference screenshot.
    \item A native-resolution candidate screenshot.
    \item Reference elements with stable IDs, visible descriptions, and
    bounding boxes in the native reference coordinate system.
\end{itemize}

Element bounding boxes localize elements but do not define region boundaries.
Existing difference annotations and evaluation rubrics are not used.

\differenceSkillHeading{Region Division}
Divide the page using only the reference screenshot and reference elements.
Do not inspect the candidate until the reference division is complete and
frozen.

Represent the page as one \texttt{page\_scope} and a flat set of visually
coherent regions.

\begin{itemize}[leftmargin=18pt,itemsep=1pt,topsep=2pt,parsep=0pt]
    \item Use visible containers, backgrounds, columns, rows, alignment,
    spacing, dividers, repetition, and reading flow as grouping evidence.
    \item Choose the smallest coherent module that preserves the context needed
    for comparison.
    \item Do not create regions around individual words, text lines, or small
    objects unless they form standalone modules.
    \item Keep elements together when they share a container, alignment system,
    spacing rhythm, or reading flow.
    \item Split modules when they have independent boundaries, gutters,
    backgrounds, alignment systems, or repeated-unit structures.
    \item Assign every reference element to exactly one primary region.
    \item Avoid overlapping regions unless visual layering makes overlap
    unavoidable.
    \item Choose region boundaries from the visible composition rather than
    mechanically unioning element boxes.
\end{itemize}

Use \texttt{page\_scope} only for complete-page properties. If an important
relationship spans multiple regions, record it as a
\texttt{relation\_candidate}.

\differenceSkillHeading{Region Mapping}
After freezing the reference division, inspect the candidate and map every
reference region as a complete unit. Preserve all reference region IDs, roles,
element memberships, and reference boxes.

Use visible content, role, container, surrounding modules, and reading-flow
position to establish correspondence.

Assign one mapping status:
\begin{itemize}[leftmargin=18pt,itemsep=1pt,topsep=2pt,parsep=0pt]
    \item \texttt{matched}: the complete corresponding module is identified;
    \item \texttt{partial}: only part of the module is identified;
    \item \texttt{unmapped}: no reliable correspondence exists;
    \item \texttt{ambiguous}: several candidate areas are plausible.
\end{itemize}

\differenceSkillHeading{Visual Evidence}
For every region, construct:
\begin{itemize}[leftmargin=18pt,itemsep=1pt,topsep=2pt,parsep=0pt]
    \item a \textbf{spatial comparison}, using the reference box at the same
    numerical coordinates in both images;
    \item a \textbf{mapped comparison}, comparing the reference region with
    its mapped candidate counterpart.
\end{itemize}

Retain complete-page comparisons for page dimensions, aspect ratio, overall
composition, margins, clipping, and overflow.

\differenceSkillHeading{Difference Generation}
Each difference has one primary scope:
\begin{itemize}[leftmargin=18pt,itemsep=1pt,topsep=2pt,parsep=0pt]
    \item \texttt{region}: changes within one coherent region;
    \item \texttt{cross\_region}: relationships involving multiple regions;
    \item \texttt{whole\_page}: page geometry and page-wide composition.
\end{itemize}

Use the narrowest scope that fully describes the visible event. Do not report
the same event at multiple scopes.

For region-level inspection, check color, typography, borders, containment,
overlap, relative size, text wrapping, alignment, stacking, padding, gutters,
and repeated spacing.

For cross-region inspection, check shared edges, row or column alignment,
gutters, ordering, overlap, containment, relative sizing, and repeated-region
distribution.

For whole-page inspection, compare native page dimensions, aspect ratio,
background, framing, composition, margins, whitespace, clipping, and overflow.

When all children share one coherent movement, resize, or reflow, report one
region-level difference instead of repeating the event for every child.
Distinct visible consequences such as overlap, clipping, or separately broken
alignment should be retained.

\differenceSkillHeading{Verification}
Verify all proposed differences in a fresh context with no access to the
generation conversation or reasoning. Supply only the visual evidence, frozen
region information, element references, and proposed differences.

Choose one action for each proposal:
\begin{itemize}[leftmargin=18pt,itemsep=1pt,topsep=2pt,parsep=0pt]
    \item \texttt{keep}: visually supported and correctly stated;
    \item \texttt{remove}: absent, unsupported, trivial, or duplicated;
    \item \texttt{correct}: supported but inaccurately described;
    \item \texttt{add}: visibly present but missing.
\end{itemize}

When multiple records describe the same event, keep the most complete one.
If a child record only repeats a coherent region-level movement, resize, or
reflow, remove it as a cascade. Retain distinct visible consequences and link
them to their underlying cause where appropriate.

\differenceSkillHeading{Severity}
Assign one severity to every retained difference:
\begin{itemize}[leftmargin=18pt,itemsep=1pt,topsep=2pt,parsep=0pt]
    \item \texttt{major}: substantially affects the overall composition,
    dominant content, or a large, repeated, or cascading portion of the page;
    \item \texttt{medium}: clearly visible at normal scale and materially
    affects one region;
    \item \texttt{minor}: localized, low-prominence, weakly visible,
    non-cascading, and limited in overall impact.
\end{itemize}

Judge severity from visual impact, prominence, affected area, repetition, and
causal reach rather than difference category alone.

\end{tcolorbox}

\captionof{figure}{
\textbf{The region-guided visual difference discovery skill used by each annotation
agent.} The skill constructs and maps coherent regions, performs complementary
spatial and mapped comparisons, discovers differences across region,
cross-region, and whole-page scopes, and verifies the resulting differences
in a fresh context.
}
\label{fig:appendix_hierarchical_difference_skill}
\par\endgroup

\begingroup
\makeatletter
\if@twocolumn
  \onecolumn
  \aftergroup\twocolumn
\fi
\makeatother
\definecolor{promptheader}{HTML}{CDD7E3}
\definecolor{promptbg}{HTML}{F6F8FB}
\definecolor{promptblue}{HTML}{4D709E}
\definecolor{promptborder}{HTML}{CDD7E3}
\tcbset{differenceVerificationBox/.style={
  enhanced,
  breakable,
  colback=promptbg,
  colframe=promptborder,
  colbacktitle=promptheader,
  coltitle=black!78,
  fonttitle=\bfseries\sffamily\small,
  boxrule=0.6pt,
  arc=2pt,
  outer arc=2pt,
  left=11pt,right=11pt,top=8pt,bottom=9pt,
  before skip=8pt,after skip=8pt,
}}
\newcommand{\differenceVerificationHeading}[1]{%
  \par\addvspace{6pt}\noindent{\color{promptblue}\bfseries\normalsize #1}\par
  \nobreak\vskip 2pt\nobreak\noindent\ignorespaces}

\begin{tcolorbox}[
    differenceVerificationBox,
    width=\linewidth,
    title={Prompt: Independent Visual Difference Verification},
    title after break={Prompt: Independent Visual Difference Verification (continued)}
]
\small

You are independently verifying one proposed visual difference between a
Golden reference image and a Candidate image.

\differenceVerificationHeading{Proposed Difference}
\noindent\texttt{<difference>}\par
\noindent\texttt{\{difference\}}\par
\noindent\texttt{</difference>}

\differenceVerificationHeading{Relevant Golden Elements}
\noindent\texttt{<elements>}\par
\noindent\texttt{\{elements\}}\par
\noindent\texttt{</elements>}

\differenceVerificationHeading{Verification Instructions}
Decide whether the proposed difference is fully supported by the supplied
visual evidence.

\begin{itemize}[leftmargin=18pt,itemsep=3pt,topsep=4pt,parsep=0pt]
    \item Each supplied comparison image is a side-by-side composite with the
    Golden reference on the left and the Candidate on the right.
    \item The relevant Region or whole-page canvas is already boxed/outlined
    in the comparison images. The box is a localization annotation only; it
    is not page content or a visual defect.
    \item Do not treat the outline itself, including differences in its color,
    stroke, size, or placement, as the proposed defect. Verify the assertion
    from the underlying rendered content.
    \item In spatial comparison evidence, Golden coordinates may be drawn on
    both sides. In mapped comparison evidence, the Candidate-side box follows
    the mapped Region and may move, change size, or be absent. That annotation
    behavior is not itself a defect.
    \item Vote \texttt{keep} only when the same subject is identifiable in both
    images and the complete assertion accurately states the visible Golden
    and Candidate conditions.
    \item Vote \texttt{remove} when the assertion is false, materially
    inaccurate, only partially supported, too ambiguous to verify, or based
    only on trivial compression, anti-aliasing, or sub-pixel variation.
    \item Judge only this assertion. Do not discover, correct, merge,
    deduplicate, assess severity, or infer HTML/CSS causes.
    \item Do not trust the proposal merely because it is detailed. Inspect
    the images independently.
\end{itemize}

\differenceVerificationHeading{Output Format}
Return JSON only:
\par\smallskip
\noindent\texttt{\{"verdict":"keep|remove",}\par
\noindent\hspace*{1em}\texttt{"reason":"one concise sentence citing the visible evidence"\}}

\end{tcolorbox}

\captionof{figure}{
The independent visual difference verification prompt used by each verifier.
Each verifier judges one proposed difference from the supplied Golden--Candidate
comparison images and relevant Golden elements, returning a binary verdict
with a concise evidence-based reason.
}
\label{fig:appendix_difference_verification_prompt}
\par\endgroup

\begingroup
\makeatletter
\if@twocolumn
  \onecolumn
  \aftergroup\twocolumn
\fi
\makeatother
\definecolor{promptheader}{HTML}{CDD7E3}
\definecolor{promptbg}{HTML}{F6F8FB}
\definecolor{promptblue}{HTML}{4D709E}
\definecolor{promptborder}{HTML}{CDD7E3}
\tcbset{finalDifferenceMergeBox/.style={
  enhanced,
  breakable,
  colback=promptbg,
  colframe=promptborder,
  colbacktitle=promptheader,
  coltitle=black!78,
  fonttitle=\bfseries\sffamily\small,
  boxrule=0.6pt,
  arc=2pt,
  outer arc=2pt,
  left=11pt,right=11pt,top=8pt,bottom=9pt,
  before skip=8pt,after skip=8pt,
}}
\newcommand{\finalDifferenceMergeHeading}[1]{%
  \par\addvspace{6pt}\noindent{\color{promptblue}\bfseries\normalsize #1}\par
  \nobreak\vskip 2pt\nobreak\noindent\ignorespaces}

\begin{tcolorbox}[
    finalDifferenceMergeBox,
    width=\linewidth,
    title={Prompt: Final Text-Only Difference Merge},
    title after break={Prompt: Final Text-Only Difference Merge (continued)}
]
\small

\finalDifferenceMergeHeading{Task}
You are performing the final text-only merge of visual Differences for one
Golden/Candidate image pair.

Every input record already received a majority \texttt{keep} decision from
three independent visual verifiers. Do not re-evaluate visual truth and do not
invent a new Difference. Your job is only to merge semantic duplicates and
select the best existing description.

\finalDifferenceMergeHeading{Rules}
\begin{itemize}[leftmargin=18pt,itemsep=3pt,topsep=4pt,parsep=0pt]
    \item Assign every \texttt{source\_difference\_key} to exactly one output
    group. Never omit a key and never use a key twice.
    \item Merge records only when they describe the same observable change to
    the same subject and the same visual property.
    \item Do not merge different properties merely because they affect the
    same element. For example, position, size, color, font, content, clipping,
    overlap, and alignment are distinct unless the records are truly alternate
    descriptions of one event.
    \item When equivalent records differ in wording, choose as
    \texttt{representative\_source\_difference\_key} the existing record whose
    description is most precise, detailed, specific, and fully supported.
    Prefer explicit subjects, locations, directions, counts, and relationships
    over vague wording.
    \item Do not rewrite descriptions. The program will copy the selected
    representative record verbatim.
    \item A singleton is valid when no other record is a semantic duplicate.
    \item Use \texttt{causal\_role: effect} only for a distinct retained
    downstream effect, and point \texttt{cause\_ids} to retained output IDs.
    Otherwise use \texttt{root} with an empty \texttt{cause\_ids} array.
    \item Output IDs must be sequential in array order:
    \texttt{difference\_001}, \texttt{difference\_002}, \ldots
\end{itemize}

\finalDifferenceMergeHeading{Input Records}
\begin{verbatim}
<candidate_differences>
{differences}
</candidate_differences>
\end{verbatim}

\finalDifferenceMergeHeading{Output Format}
Return JSON only, with exactly this shape:
\begin{verbatim}
{
  "case_id": {case_id},
  "pair_id": {pair_id},
  "groups": [
    {
      "id": "difference_001",
      "representative_source_difference_key": "one key from this group",
      "source_difference_keys": ["all equivalent source keys"],
      "causal_role": "root|effect",
      "cause_ids": []
    }
  ]
}
\end{verbatim}

\end{tcolorbox}

\captionof{figure}{
\textbf{Prompt used for the final text-only consolidation of majority-verified visual
Differences.} The model groups semantic duplicates, selects an existing
representative description without rewriting it, and retains distinct
properties and downstream effects.
}
\label{fig:appendix_prompt_final_difference_merge}
\par\endgroup

\begin{table*}[tbhp]
\centering

\setlength{\tabcolsep}{5pt}
\renewcommand{\arraystretch}{1.12}
\begin{adjustbox}{width=0.99\textwidth,center}
\begin{tabular}{p{2.4cm} p{4.0cm} p{2.8cm} p{6.3cm}}
\toprule
\textbf{Dimension} & \textbf{Definition} & \textbf{Sub-dimension} & \textbf{Definition} \\
\midrule

\multirow{3}{*}{\textbf{Layout}}
& \multirow{3}{4.0cm}{Differences in the global or page-level structure and composition.}
& Page Geometry
& Differences in page dimensions, aspect ratio, or orientation. \\

& & Layout Skeleton
& Differences in the major structural organization of the page, such as columns, sections, headers, sidebars, or other major regions. \\

& & Global Composition
& Differences in the page-wide positioning, distribution, balance, alignment, or arrangement of major regions. \\

\midrule

\multirow{5}{*}{\textbf{Relation}}
& \multirow{5}{4.0cm}{Differences in spatial relationships or local organization among elements, or between elements and their surrounding boundaries.}
& Position
& Differences in the absolute or relative positions of elements. \\

& & Alignment
& Differences in horizontal or vertical alignment, shared edges, centers, axes, or baselines. \\

& & Spacing
& Differences in gaps, margins, padding, gutters, clearance, or other distances between elements or boundaries. \\

& & Topology
& Differences in containment, overlap, touching, occlusion, or inside/outside relationships. \\

& & Flow
& Differences in how text or other elements locally wrap, reflow, stack, or reorganize in response to surrounding elements or available space. \\

\midrule

\multirow{4}{*}{\textbf{Content Integrity}}
& \multirow{4}{4.0cm}{Differences in what semantic information is present, represented, or accessible.}
& Text \& Data
& Differences in wording, spelling, punctuation, numbers, dates, URLs, labels, or data values. \\

& & Visual Content
& Differences in the semantic identity or depicted content of images, photographs, illustrations, or other visual assets. \\

& & Symbols \& Graphics
& Differences involving icons, logos, glyphs, symbols, or similar semantic graphical elements. \\

& & Structured Content
& Differences in the semantic content or components of charts, tables, diagrams, lists, or other structured representations. \\

\midrule

\multirow{4}{*}{\textbf{Visual Properties}}
& \multirow{4}{4.0cm}{Differences in the intrinsic visual appearance or geometry of an element while its semantic identity remains unchanged.}
& Color \& Appearance
& Differences in color, fill, brightness, contrast, opacity, gradient, or similar appearance properties. \\

& & Typography
& Differences in font family, font size, weight, style, letter spacing, line height, or text decoration. \\

& & Size \& Shape
& Differences in an element's width, height, aspect ratio, scale, or geometric shape. \\

& & Border \& Effects
& Differences in borders, strokes, dividers, corner radius, shadows, outlines, decorative rules, or similar visual effects. \\

\bottomrule
\end{tabular}
\end{adjustbox}
\caption{\textbf{Definition of evaluation dimensions and sub-dimensions.}}
\label{tab:appendix_add_dimension_taxonomy}
\end{table*}

\begingroup
\makeatletter
\if@twocolumn
  \onecolumn
  \aftergroup\twocolumn
\fi
\makeatother
\definecolor{promptheader}{HTML}{CDD7E3}
\definecolor{promptbg}{HTML}{F6F8FB}
\definecolor{promptblue}{HTML}{4D709E}
\definecolor{promptborder}{HTML}{CDD7E3}
\tcbset{dimensionAnnotationBox/.style={
  enhanced,
  breakable,
  colback=promptbg,
  colframe=promptborder,
  colbacktitle=promptheader,
  coltitle=black!78,
  fonttitle=\bfseries\sffamily\small,
  boxrule=0.6pt,
  arc=2pt,
  outer arc=2pt,
  left=11pt,right=11pt,top=8pt,bottom=9pt,
  before skip=8pt,after skip=8pt,
}}
\newcommand{\dimensionAnnotationHeading}[1]{%
  \par\addvspace{6pt}\noindent{\color{promptblue}\bfseries\normalsize #1}\par
  \nobreak\vskip 2pt\nobreak\noindent\ignorespaces}

\begin{tcolorbox}[
    dimensionAnnotationBox,
    width=\linewidth,
    title={Prompt: Visual Difference Dimension Annotation},
    title after break={Prompt: Visual Difference Dimension Annotation (continued)}
]
\small

\dimensionAnnotationHeading{Role}
You are an expert annotator for a visual difference benchmark.

You are given a golden difference description describing a discrepancy between
a reference image and a candidate image.

\dimensionAnnotationHeading{Task}
\begin{enumerate}[leftmargin=18pt,itemsep=2pt,topsep=2pt,parsep=0pt]
    \item Identify all applicable high-level dimensions from the taxonomy below.
    \item A single golden difference may receive one or multiple dimension tags.
    \item For each assigned dimension, provide a short reasoning explaining why
    the original golden difference belongs to that dimension.
\end{enumerate}

\dimensionAnnotationHeading{Taxonomy}
\noindent\textbf{1. Layout}\par\nobreak\smallskip\noindent
Differences in the global or page-level structure and composition.
\begin{itemize}[leftmargin=18pt,itemsep=1pt,topsep=2pt,parsep=0pt]
    \item \textbf{Page Geometry}: page dimensions, aspect ratio, or orientation.
    \item \textbf{Layout Skeleton}: major structural regions such as columns,
    sections, headers, or sidebars.
    \item \textbf{Global Composition}: page-wide positioning, distribution,
    balance, or alignment of major regions.
\end{itemize}
Use \texttt{layout} when the discrepancy concerns macro structure or
page-level composition rather than only an individual element or local spatial
relationship.

\par\addvspace{5pt}\noindent\textbf{2. Relation}\par\nobreak\smallskip\noindent
Differences in spatial relationships between elements or between an element and
its surrounding boundary.
\begin{itemize}[leftmargin=18pt,itemsep=1pt,topsep=2pt,parsep=0pt]
    \item \textbf{Position}: absolute or relative positions.
    \item \textbf{Alignment}: shared edges, centers, axes, or baselines.
    \item \textbf{Spacing}: gaps, margins, padding, gutters, or clearance.
    \item \textbf{Topology}: containment, overlap, touching, occlusion, or
    inside/outside relationships.
\end{itemize}
Use \texttt{relation} when the discrepancy concerns where elements are located
or how they spatially interact with other elements or boundaries.

\par\addvspace{5pt}\noindent\textbf{3. Content Integrity}\par\nobreak\smallskip\noindent
Differences in what semantic content is present or represented.
\begin{itemize}[leftmargin=18pt,itemsep=1pt,topsep=2pt,parsep=0pt]
    \item \textbf{Text \& Data}: wording, spelling, punctuation, numbers,
    dates, URLs, labels, or values.
    \item \textbf{Visual Content}: image or illustration identity and depicted
    semantic content.
    \item \textbf{Symbols \& Graphics}: icons, logos, glyphs, and symbols.
    \item \textbf{Structured Content}: semantic components of charts, tables,
    diagrams, lists, or other structured representations.
\end{itemize}
This dimension also includes semantic content that is missing, added,
substituted, duplicated, obscured, or otherwise inaccessible.

\par\addvspace{5pt}\noindent\textbf{4. Visual Properties}\par\nobreak\smallskip\noindent
Differences in the intrinsic visual appearance or geometry of an element while
its semantic identity remains unchanged.
\begin{itemize}[leftmargin=18pt,itemsep=1pt,topsep=2pt,parsep=0pt]
    \item \textbf{Color \& Appearance}: color, fill, brightness, contrast,
    opacity, or gradient.
    \item \textbf{Typography}: font family, size, weight, style, letter spacing,
    line height, or decoration.
    \item \textbf{Size \& Shape}: width, height, aspect ratio, scale, or
    geometric shape.
    \item \textbf{Border \& Effects}: borders, strokes, corner radius, shadows,
    or outlines.
\end{itemize}
Use \texttt{visual\_properties} when the discrepancy concerns how an element
itself is visually rendered rather than its semantic identity or spatial
relationship.

\dimensionAnnotationHeading{Multi-Tag Annotation}
A golden difference may belong to multiple dimensions simultaneously.
Assign multiple tags only when the original description explicitly contains
meaningful discrepancies from multiple dimensions. Do not assign a dimension
only because it could be a possible consequence of the described change.

\dimensionAnnotationHeading{Annotation Principles}
\begin{enumerate}[leftmargin=18pt,itemsep=2pt,topsep=2pt,parsep=0pt]
    \item \textbf{Use explicit evidence only.}
    Assign a dimension only when that aspect is directly supported by the
    golden difference description.

    \item \textbf{Allow multiple dimensions when multiple aspects are explicitly described.}
    The four dimensions are not mutually exclusive.

    \item \textbf{Classify according to the level and nature of the change.}
    Intrinsic appearance or geometry corresponds to
    \texttt{visual\_properties}; spatial organization to \texttt{relation};
    semantic information or accessibility to \texttt{content\_integrity}; and
    macro page structure to \texttt{layout}.

    \item \textbf{Distinguish visual-form changes from semantic content loss.}
    Changes in line count, size, arrangement, framing, or shape alone do not
    imply \texttt{content\_integrity}. Assign it when semantic content is
    explicitly missing, clipped, truncated, obscured, cut off, or otherwise
    inaccessible. If such loss is caused by a spatial boundary or overlap,
    additionally assign \texttt{relation}.

    \item \textbf{Use the minimum sufficient set of tags.}
    Every assigned dimension must correspond to a directly described and
    independently meaningful aspect of the difference.
\end{enumerate}

\dimensionAnnotationHeading{Input}
Each item below is an independent golden difference. Annotate every
\texttt{difference\_id} exactly once.

\begin{verbatim}
{differences}
\end{verbatim}

\dimensionAnnotationHeading{Output Format}
Return a strictly valid JSON array only. Use only the following dimension
names: \texttt{layout}, \texttt{relation}, \texttt{content\_integrity}, and
\texttt{visual\_properties}.

\begin{verbatim}
[
  {
    "difference_id": "g1",
    "dimension_reasoning": [
      {
        "dimension": "relation",
        "reasoning":
          "The discrepancy changes the spatial relationship between elements."
      },
      {
        "dimension": "content_integrity",
        "reasoning":
          "The discrepancy also makes semantic content unavailable."
      }
    ]
  }
]
\end{verbatim}

\end{tcolorbox}

\captionof{figure}{
Prompt used for multi-label dimension annotation of golden visual differences.
The annotator assigns only explicitly supported dimensions and provides a
rationale for each assigned label.
}
\label{fig:appendix_prompt_dimension_annotation}
\par\endgroup

\begingroup
\makeatletter
\if@twocolumn
  \onecolumn
  \aftergroup\twocolumn
\fi
\makeatother
\definecolor{promptheader}{HTML}{CDD7E3}
\definecolor{promptbg}{HTML}{F6F8FB}
\definecolor{promptblue}{HTML}{4D709E}
\definecolor{promptborder}{HTML}{CDD7E3}
\tcbset{subdimensionAnnotationBox/.style={
  enhanced,
  breakable,
  colback=promptbg,
  colframe=promptborder,
  colbacktitle=promptheader,
  coltitle=black!78,
  fonttitle=\bfseries\sffamily\small,
  boxrule=0.6pt,
  arc=2pt,
  outer arc=2pt,
  left=11pt,right=11pt,top=8pt,bottom=9pt,
  before skip=8pt,after skip=8pt,
}}
\newcommand{\subdimensionAnnotationHeading}[1]{%
  \par\addvspace{6pt}\noindent{\color{promptblue}\bfseries\normalsize #1}\par
  \nobreak\vskip 2pt\nobreak\noindent\ignorespaces}

\begin{tcolorbox}[
    subdimensionAnnotationBox,
    width=\linewidth,
    title={Prompt: Visual Difference Sub-dimension Annotation},
    title after break={Prompt: Visual Difference Sub-dimension Annotation (continued)}
]
\small

\subdimensionAnnotationHeading{Role}
You are an expert annotator for a visual difference benchmark.

Each golden difference has already been assigned one or more high-level
dimensions. For each assigned dimension, you are given the original golden
difference, the high-level dimension, and the reasoning explaining why that
dimension applies.

\subdimensionAnnotationHeading{Task}
Assign all applicable sub-dimension tags within each already-assigned
high-level dimension.

The high-level dimension assignments are fixed. Do NOT change, remove, add,
or reconsider any high-level dimension.

\subdimensionAnnotationHeading{Taxonomy}
\noindent\textbf{1. Layout}
\begin{itemize}[leftmargin=18pt,itemsep=1pt,topsep=2pt,parsep=0pt]
    \item \texttt{page\_geometry}: page dimensions, aspect ratio, or orientation.
    \item \texttt{layout\_skeleton}: major structural organization such as
    columns, sections, headers, sidebars, or other major page regions.
    \item \texttt{global\_composition}: page-wide positioning, distribution,
    balance, alignment, or arrangement of major regions.
\end{itemize}

\par\addvspace{5pt}\noindent\textbf{2. Relation}
\begin{itemize}[leftmargin=18pt,itemsep=1pt,topsep=2pt,parsep=0pt]
    \item \texttt{position}: absolute or relative positions of elements.
    \item \texttt{alignment}: shared edges, centers, axes, or baselines.
    \item \texttt{spacing}: gaps, margins, padding, gutters, or clearance.
    \item \texttt{topology}: containment, overlap, touching, occlusion, or
    boundary relationships.
    \item \texttt{flow}: local wrapping, reflow, stacking, or reorganization
    caused by surrounding elements or available space.
\end{itemize}

\par\addvspace{5pt}\noindent\textbf{3. Content Integrity}
\begin{itemize}[leftmargin=18pt,itemsep=1pt,topsep=2pt,parsep=0pt]
    \item \texttt{text\_and\_data}: textual or numerical information.
    \item \texttt{visual\_content}: images, photographs, illustrations, or
    other semantic visual assets.
    \item \texttt{symbols\_and\_graphics}: icons, logos, glyphs, or symbols.
    \item \texttt{structured\_content}: charts, tables, diagrams, lists, or
    other structured representations.
\end{itemize}

\par\addvspace{5pt}\noindent\textbf{4. Visual Properties}
\begin{itemize}[leftmargin=18pt,itemsep=1pt,topsep=2pt,parsep=0pt]
    \item \texttt{color\_and\_appearance}: color, fill, brightness, contrast,
    opacity, or gradient.
    \item \texttt{typography}: font family, size, weight, style, letter
    spacing, line height, or decoration.
    \item \texttt{size\_and\_shape}: width, height, aspect ratio, scale, or
    geometric shape.
    \item \texttt{border\_and\_effects}: borders, strokes, dividers, corner
    radius, shadows, outlines, or decorative rules.
\end{itemize}

\subdimensionAnnotationHeading{Annotation Principles}
\begin{enumerate}[leftmargin=18pt,itemsep=2pt,topsep=2pt,parsep=0pt]
    \item \textbf{Keep the high-level dimension fixed.}
    Only select sub-dimensions belonging to the provided high-level dimension.

    \item \textbf{Use both the original difference and dimension reasoning.}
    The original difference provides the complete discrepancy, while the
    reasoning indicates which aspect is relevant to the current dimension.

    \item \textbf{Multiple sub-dimensions are allowed.}
    Assign multiple tags only when multiple independently meaningful aspects
    are explicitly described.

    \item \textbf{Use the minimum sufficient set.}
    Do not infer potential causes or downstream consequences.

    \item \textbf{Distinguish relation sub-dimensions carefully.}
    Use \texttt{position} for location, \texttt{alignment} for shared spatial
    references, \texttt{spacing} for distances, \texttt{topology} for overlap
    or containment, and \texttt{flow} for local wrapping or reorganization.

    \item \textbf{Distinguish local relation from page-level layout.}
    Local spatial organization belongs to \texttt{relation}, while macro
    organization of major page regions belongs to \texttt{layout}.

    \item \textbf{Classify content by the affected semantic element.}
    Missing, added, duplicated, clipped, or obscured content is categorized
    according to whether it is text/data, visual content, symbols/graphics,
    or structured content.

    \item \textbf{Classify visual properties by the intrinsic property.}
    Select the sub-dimension corresponding directly to the changed visual
    property.
\end{enumerate}

\subdimensionAnnotationHeading{Input}
Each item contains a \texttt{difference\_id}, the original
\texttt{difference}, and one or more entries in
\texttt{dimension\_reasoning}.

\begin{verbatim}
{differences}
\end{verbatim}

\subdimensionAnnotationHeading{Output Format}
Return a strictly valid JSON array only. Preserve every
\texttt{difference\_id}, high-level dimension, and reasoning exactly, and
add a \texttt{subdimensions} field to every existing dimension entry.

\begin{verbatim}
[
  {
    "difference_id": "g1",
    "dimension_reasoning": [
      {
        "dimension": "relation",
        "reasoning":
          "The discrepancy changes both the position and alignment...",
        "subdimensions": [
          "position",
          "alignment"
        ]
      },
      {
        "dimension": "visual_properties",
        "reasoning":
          "The discrepancy also changes the intrinsic size...",
        "subdimensions": [
          "size_and_shape"
        ]
      }
    ]
  }
]
\end{verbatim}

Do not modify the provided high-level dimensions or reasoning.\\
Do not add or remove high-level dimensions.\\
Do not rewrite the golden difference.\\
Do not output confidence scores or explanations outside the JSON array.

\end{tcolorbox}

\captionof{figure}{
\textbf{Prompt for visual difference sub-dimension annotation.}
Given fixed high-level dimension labels and their rationales, the annotator
assigns the applicable fine-grained sub-dimensions while preserving the
original annotations.
}
\label{fig:appendix_prompt_subdimension_annotation}
\par\endgroup

\begingroup
\makeatletter
\if@twocolumn
  \onecolumn
  \aftergroup\twocolumn
\fi
\makeatother
\definecolor{promptheader}{HTML}{CDD7E3}
\definecolor{promptbg}{HTML}{F6F8FB}
\definecolor{promptblue}{HTML}{4D709E}
\definecolor{promptborder}{HTML}{CDD7E3}
\tcbset{dimensionEvaluationBox/.style={
  enhanced,
  breakable,
  colback=promptbg,
  colframe=promptborder,
  colbacktitle=promptheader,
  coltitle=black!78,
  fonttitle=\bfseries\sffamily\small,
  boxrule=0.6pt,
  arc=2pt,
  outer arc=2pt,
  left=11pt,right=11pt,top=8pt,bottom=9pt,
  before skip=8pt,after skip=8pt,
}}
\newcommand{\dimensionEvaluationHeading}[1]{%
  \par\addvspace{6pt}\noindent{\color{promptblue}\bfseries\normalsize #1}\par
  \nobreak\vskip 2pt\nobreak\noindent\ignorespaces}

\begin{tcolorbox}[
    dimensionEvaluationBox,
    width=\linewidth,
    title={Prompt: Dimension-Specific Visual Difference Evaluation},
    title after break={Prompt: Dimension-Specific Visual Difference Evaluation (continued)}
]
\small

You are an evaluator for a visual difference benchmark.

\dimensionEvaluationHeading{Current Dimension}
\noindent\texttt{\{dimension\}}

\dimensionEvaluationHeading{Dimension Focus}
\noindent\texttt{\{DIMENSION\_FOCUS[dimension]\}}

The golden differences have already been assigned to this dimension during benchmark
annotation. Do not reclassify or question those tags.

For each golden difference, use its provided \texttt{dimension\_reasoning} to identify the aspect
that matters for the CURRENT DIMENSION. Judge the full original golden description only
with respect to that aspect.

The prediction items are presented in a batch. They have NOT been rewritten, split,
dimension-tagged, or explicitly mapped to the golden differences.

Your task for THIS BATCH is to collect evidence, not to make the final case-level score.

\dimensionEvaluationHeading{Evaluation Rules}
\begin{enumerate}[leftmargin=18pt,itemsep=3pt,topsep=4pt,parsep=0pt]
    \item For each golden difference, determine whether one or more prediction items in this
    batch address the same underlying target/aspect in the current dimension.

    \item Semantic equivalence is sufficient. Exact wording is not required.

    \item A prediction can be compound. It may provide evidence for more than one golden
    difference. Do not require a one-to-one mapping.

    \item For each relevant gold, report:
    \begin{itemize}[leftmargin=15pt,itemsep=1pt,topsep=2pt,parsep=0pt]
        \item \texttt{support = "full"} if this batch fully captures the dimension-relevant gold discrepancy.
        \item \texttt{support = "partial"} if it captures a meaningful but incomplete part.
        \item \texttt{support = "none"} if this batch provides no correct support.
    \end{itemize}

    \item \texttt{same\_target\_error} is true only when this batch makes an incorrect or contradictory
    claim about the SAME target/aspect in the CURRENT DIMENSION.
    An unrelated extra claim must NOT be treated as \texttt{same\_target\_error}.

    \item Information or errors that belong exclusively to another dimension must be ignored.

    \item Repeated or paraphrased mentions of the same discrepancy never receive extra credit.
    Return all \texttt{matched\_prediction\_ids} so repetition can be detected later.

    \item Unsupported claims:
    Mark a prediction item as unsupported only if:
    \begin{itemize}[leftmargin=15pt,itemsep=1pt,topsep=2pt,parsep=0pt]
        \item it makes a substantive claim in the CURRENT DIMENSION, and
        \item that claim is not supported by any provided golden difference in this dimension.
    \end{itemize}
    Such a claim is a candidate hallucinated difference.
    Do NOT mark a prediction as unsupported merely because it belongs to another dimension.

    \item The FULL gold subset for this case/dimension is provided below. Therefore an
    unsupported judgment should be made against all golds in the current dimension,
    not only against a local subset.

    \item Do not rewrite or split the gold or prediction items.
\end{enumerate}

\dimensionEvaluationHeading{Golden Differences}
\noindent\texttt{\{gold\_json\}}

\dimensionEvaluationHeading{Prediction Batch}
\noindent\texttt{\{pred\_json\}}

\dimensionEvaluationHeading{Output Format}
Return JSON only:

\begin{verbatim}
{
  "gold_evidence": [
    {
      "gold_id": "<gold_id>",
      "support": "<full | partial | none>",
      "same_target_error": <true | false>,
      "matched_prediction_ids": ["<prediction_id>", "..."],
      "reasoning": "<brief current-dimension reasoning>"
    }
  ],
  "unsupported_claims": [
    {
      "prediction_id": "<prediction_id>",
      "reasoning":
        "<why this is an unsupported claim in the current dimension>"
    }
  ]
}
\end{verbatim}

\dimensionEvaluationHeading{Requirements}
\begin{itemize}[leftmargin=18pt,itemsep=2pt,topsep=2pt,parsep=0pt]
    \item Return one \texttt{gold\_evidence} entry for EVERY provided \texttt{gold\_id}.
    \item \texttt{matched\_prediction\_ids} may be empty.
    \item Do not invent prediction IDs.
    \item Do not output confidence scores.
    \item Do not output text outside the JSON object.
\end{itemize}

\end{tcolorbox}

\captionof{figure}{\textbf{Prompt for dimension-conditioned semantic parsing in evaluation.} The prompt assesses whether model predictions fully and correctly capture the dimension-specific aspects of golden differences based solely on textual descriptions, without accessing the original images.
}
\label{fig:appendix_prompt_evaluation_parsing}
\par\endgroup

\begingroup
\makeatletter
\if@twocolumn
  \onecolumn
  \aftergroup\twocolumn
\fi
\makeatother
\definecolor{promptheader}{HTML}{CDD7E3}
\definecolor{promptbg}{HTML}{F6F8FB}
\definecolor{promptblue}{HTML}{4D709E}
\definecolor{promptborder}{HTML}{CDD7E3}
\tcbset{modelPredictionBox/.style={
  enhanced,
  breakable,
  colback=promptbg,
  colframe=promptborder,
  colbacktitle=promptheader,
  coltitle=black!78,
  fonttitle=\bfseries\sffamily\small,
  boxrule=0.6pt,
  arc=2pt,
  outer arc=2pt,
  left=11pt,right=11pt,top=8pt,bottom=9pt,
  before skip=8pt,after skip=8pt,
}}
\newcommand{\modelPredictionHeading}[1]{%
  \par\addvspace{6pt}\noindent{\color{promptblue}\bfseries\normalsize #1}\par
  \nobreak\vskip 2pt\nobreak\noindent\ignorespaces}

\begin{tcolorbox}[
    modelPredictionBox,
    width=\linewidth,
    title={Prompt: Visual Difference Prediction},
    title after break={Prompt: Visual Difference Prediction (continued)}
]
\small

Carefully compare Image 1, the reference image, with Image 2, the candidate image.
Identify all reliably visible visual differences between the two images.

Focus especially on differences across the following four aspects.

\modelPredictionHeading{Layout}
Look for differences in the global or page-level structure and composition,
such as page geometry, major regions, columns, sections, and overall arrangement.

\modelPredictionHeading{Relation}
Look for differences in spatial relationships or local organization among
elements, such as position, alignment, spacing, overlap, containment, and
local flow or wrapping.

\modelPredictionHeading{Content Integrity}
Look for differences in whether meaningful content is correctly present and
preserved, such as missing, added, changed, incorrect, clipped, obscured, or
incomplete text, images, icons, charts, tables, diagrams, or other semantic content.

\modelPredictionHeading{Visual Properties}
Look for differences in the intrinsic appearance or geometry of elements,
such as color, typography, size, shape, borders, opacity, shadows, effects,
and other appearance changes.

\par\addvspace{6pt}\noindent
Use these four aspects as guidance for comprehensive inspection, but do not
treat them as a required inspection order or output categorization.

Do not focus only on the most salient or content-related differences.
Inspect the full spatial extent of both images and continue until no
additional reliably visible differences can be identified.

When referring to an element, describe it using enough visible information to
uniquely locate it, such as its content, appearance, role, and position in the image.

\modelPredictionHeading{Requirements}
\begin{itemize}[leftmargin=18pt,itemsep=3pt,topsep=4pt,parsep=0pt]
    \item Return one separate array item for each distinct visual difference.
    \item Report every reliably visible difference; the number of differences is not fixed.
    \item Do not stop after finding only a few obvious differences.
    \item Do not combine multiple independently observable differences into one broad description.
    \item Do not duplicate or substantially overlap descriptions.
    \item Do not infer causes, intent, or unsupported differences.
    \item Each description must clearly identify the affected element or region.
    \item Each description must use exactly this form:\par
    \noindent ``In the reference image, ... In the candidate image, ...''
    \item Keep each description concise, preferably one or two sentences.
\end{itemize}

Before returning the final answer, make sure you have considered all four
aspects and inspected the complete images.

\modelPredictionHeading{Output Format}
Return JSON only:

\begin{verbatim}
{
  "differences": [
    {
      "id": "d1",
      "description":
        "In the reference image, ... In the candidate image, ..."
    },
    {
      "id": "d2",
      "description":
        "In the reference image, ... In the candidate image, ..."
    }
  ]
}
\end{verbatim}

\end{tcolorbox}

\captionof{figure}{
\textbf{Unified prompt used by all evaluated models to predict visual differences.}
The four dimensions guide comprehensive inspection without imposing an
inspection order or dimension labels on the output descriptions.
}
\label{fig:appendix_prompt_model_prediction}
\par\endgroup

\end{document}